\documentclass[letterpaper]{article} 
\usepackage{aaai2027}  
\usepackage[hyphens]{url}  
\usepackage{graphicx} 
\usepackage{natbib}  
\usepackage{caption} 
\usepackage{algorithm}
\usepackage{algorithmic}
\usepackage{bm}
\usepackage{subfigure}
\usepackage{multirow}
\usepackage{array}
\usepackage{colortbl}
\usepackage{dashrule}
\usepackage{arydshln}
\usepackage{capt-of} 
\usepackage{amsmath}

\usepackage{newfloat}
\usepackage{listings}
\DeclareCaptionStyle{ruled}{labelfont=normalfont,labelsep=colon,strut=off} 
\floatstyle{ruled}
\newfloat{listing}{tb}{lst}{}
\floatname{listing}{Listing}

\usepackage{booktabs}

\title{RGB SLAM with Deep Flow Priors and Per-Pixel Planar \\Gaussian Representations}
\author {
    Pengchong Hu,
    Zhizhong Han
}
\affiliations {
    Machine Perception Lab, Wayne State University, Detroit, MI, USA\\
    pchu@wayne.edu, h312h@wayne.edu
}

\begin{document}

\maketitle

\begin{abstract}
RGB SLAM aims to jointly estimate scene geometry and camera poses from an RGB image sequence. The problem becomes even more challenging with a growing demand for novel view synthesis in VR and AR. Recent methods map scenes and estimate camera poses with 3D Gaussian functions by minimizing rendering errors through 3D Gaussian Splatting (3DGS). However, the performance in image rendering and camera pose estimation is still limited due to issues including the lack of depth information, inadequate Gaussians under limited memory, and poor robustness in indoor or outdoor environments. To resolve these issues, we propose an RGB SLAM method. Our key idea is to employ a pretrained flow prior to estimate depth maps and camera poses during tracking, and learn per-pixel planar Gaussian functions for high-fidelity rendering in mapping. We leverage depth maps estimated with the flow prior to bridge tracking and mapping, which are highly parallelized for better efficiency. We report numerical and visual comparisons on widely used benchmarks to evaluate performance and validate our design choices. Extensive evaluations show great advantages over state-of-the-art methods in accuracy and robustness. Project page: \url{https://machineperceptionlab.github.io/FlowPlanar-SLAM-Project}.
\end{abstract}

\section{Introduction}
Visual SLAM is a crucial problem in 3D computer vision. It aims to jointly track cameras and map a scene, which plays an important role in VR, AR, and robotics. Recent methods address this problem using either RGB images alone or sensor-captured depth information. Although sensor-captured depth provides direct 3D geometry and can improve performance, it requires additional sensors and typically has a limited sensing range, which restricts its applicability when such sensors are unavailable or impractical. This drawback motivates the development of better RGB-only SLAM solutions.

With the growing demand for novel view synthesis, recent SLAM methods~\cite{Zhu2021NICESLAM,wang2023coslam,Hu2023LNI-ADFP,Sandström2023ICCVpointslam,nicerslam,MatsukiCVPR2024_monogs,keetha2024splatam,yugay2023gaussianslam,hhuang2024photoslam,homeyer2024droidsplat,sandstrom2024splatslam} learn either NeRF or 3D Gaussians to represent radiance fields in scenes during mapping. To pursue higher efficiency and better performance, these methods usually rely on depth input to recover the radiance field. Some RGB-only methods~\cite{nicerslam,sandstrom2024splatslam,zhang2024glorieslamgloballyoptimizedrgbonly} instead use monocular depth priors that predict depth from RGB images. However, these predictions are scale ambiguous and inconsistent across views, requiring alignment to correct their scale and shift before use. The alignment error usually degrades the performance. Hence, jointly estimating camera poses, radiance fields, and geometry from RGB images remains challenging.

To overcome this challenge, we introduce an RGB SLAM method. Our novelty lies in a two-thread parallel tracking strategy with a deep flow prior for estimating camera poses and multi-view-consistent depth maps, achieving strong robustness and generalization across both indoor and outdoor scenes, alongside a per-pixel planar Gaussian representation for modeling radiance fields in SLAM. With these novel modules, we also introduce novel tracking and mapping strategies that work seamlessly together, leading to state-of-the-art performance in camera estimation, reconstruction, and view rendering. Specifically, the flow prior works with multi-view consistency constraints in the optimization, inferring multi-view- and scale-consistent depth maps. Additionally, our per-pixel planar Gaussians not only significantly improve the rendering quality by supporting a large number of Gaussians, but also reduce storage overhead and enable parallel learning. Our numerical and visual comparisons on widely used benchmarks validate the effectiveness of key components and show great advantages over recent RGB SLAM methods. Our main contributions are listed below.

\begin{itemize}
\item We introduce a novel per-pixel planar Gaussian representation for modeling radiance fields in RGB SLAM. It significantly improves rendering quality and runtime efficiency while reducing peak GPU memory consumption.
\item We introduce novel tracking and mapping strategies that integrate efficient Gaussian representations with a deep flow prior, enabling robust tracking, mapping, and novel view synthesis using only RGB images.
\item We report state-of-the-art performance and demonstrate advantages over recent SLAM methods in terms of accuracy and robustness.
\end{itemize}

\section{Related Work}
\noindent\textbf{Dense Visual SLAM. }
Leveraging multi-view consistency, multi-view stereo (MVS) methods~\cite{schoenberger2016sfm,schoenberger2016mvs} estimate dense depth maps and camera poses simultaneously from multiple RGB images. Unlike MVS, existing dense visual SLAM systems mainly follow the tracking and mapping process introduced by~\citet{5336495ParallelTracking}, and utilize handcrafted or learned features throughout the pipeline. KinectFusion~\cite{kinectfusion} demonstrates real-time SLAM by using the iterative closest point (ICP) for camera tracking and TSDF-Fusion to update the scene geometry. To improve the efficiency of dense mapping, subsequent works explored different data structures, including surface elements (surfels)~\cite{whelan2015elasticfusion, whelan2016elasticfusion}, voxel hashing~\cite{chen2013scalable, kahler2015very, dai2017bundlefusion}, and octrees~\cite{Octree-basedfusion, Octree-BasedVolumetricSLAM}. BAD-SLAM~\cite{schops2019badslam} introduces direct bundle adjustment (BA) to jointly optimize the key frame poses and 3D scene geometry. Recent dense visual SLAM systems~\cite{teigen2023rgbd,sucar2021imap,Sandström2023ICCVpointslam,teed2021droid,Zhu2021NICESLAM,jiang2025query} integrate neural representation or learned features with traditional SLAM to achieve more accurate and robust mapping and tracking. DROID-SLAM~\cite{teed2021droid} proposes a dense optical flow estimation architecture to refine the estimated optical flow and camera poses iteratively, enhancing camera tracking performance. We show better efficiency over DROID-SLAM by the two-thread parallel camera tracking strategy.

\noindent\textbf{RGB-only Dense Visual SLAM. }
Inspired by NeRF~\cite{mildenhall2020nerf}, neural implicit representations have been applied to multi-view 3D reconstruction~\cite{sijia2023quantized,jiang2024sensing}, and several dense SLAM methods~\cite{rosinol2022nerfslam,nicerslam,zhang2023goslam,zhang2024hislam} also adopt them in tracking and mapping. NeRF-SLAM~\cite{rosinol2022nerfslam} uses DROID-SLAM~\cite{teed2021droid} as the tracking thread, and uses the volumetric neural radiance field to map the scene geometry. NICER-SLAM~\cite{nicerslam} introduces hierarchical feature grids in mapping and tracking. Unlike the above methods, which do not maintain global map consistency well, GlORIE-SLAM~\cite{zhang2024glorieslamgloballyoptimizedrgbonly} proposes a point-based representation for mapping, and includes loop closure and online global bundle adjustment (BA) for robust tracking. However, the point map includes redundant points, which incurs heavy storage overhead. Additionally, the depth-guided sampling during rendering makes the method sensitive to noise in the estimated depth. 

With the emergence of 3D Gaussian Splatting~\cite{kerbl3Dgaussians} and its promising rendering efficiency and quality, recent methods~\cite{MatsukiCVPR2024_monogs,sandstrom2024splatslam,homeyer2024droidsplat,yan2023gs,hhuang2024photoslam,zhang2026flashmono} have integrated it into SLAM pipelines for differentiable image rendering. However, these methods, such as MonoGS~\cite{MatsukiCVPR2024_monogs} and DROID-Splat~\cite{homeyer2024droidsplat}, choose to maintain a global Gaussian map for the entire scene, which degrades their rendering quality when scaling to large scenes. To address this, we propose per-pixel planar Gaussians that model only frame-specific scene portions, improving rendering quality, reducing peak GPU memory consumption, and enabling parallel training to accelerate Gaussian learning in SLAM.

\begin{figure}[t] 
\centering
\includegraphics[width=\linewidth]{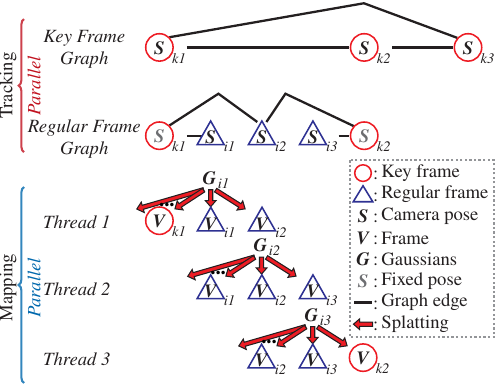}
    \caption{Overview of our method.}
    \label{fig:Overview}
\end{figure} 

\noindent\textbf{Gaussian Alignment. }
Recently, several works~\cite{xu2024grm,gslrm2024,gao2024meshbasedgaussiansplattingrealtime,luiten2023dynamic3dgs,seidenschwarz2024dynomoonlinepointtracking,zakharov2024gh} have focused on aligning 3D Gaussians to various entities. However, in these approaches, Gaussians are either independent of camera poses or associated with many attributes. In contrast, our per-pixel planar Gaussians directly associate Gaussian positions with camera poses, focusing each Gaussian on the current and neighboring frames. This design removes the need to maintain a global set of Gaussians over the entire scene during training, thereby improving our efficiency.

Unlike VTGS-SLAM~\cite{Hu2025VTGSSLAM} and SGAD-SLAM~\cite{Hu2026sgadslam}, which require sensor-captured depth, our method only uses RGB images, with per-pixel planar Gaussians and a two-thread tracking strategy. Moreover, we can assign Gaussians to individual pixels and allow them to adjust their locations along rays, producing many more Gaussians and better rendering.

\section{Method}
\noindent\textbf{Overview. }We illustrate our method in Fig.~\ref{fig:Overview}. We aim to estimate camera poses $\{\bm{S}_i\}_{i=1}^I$ and per-pixel planar Gaussians $\{\bm{G}_i\}_{i=1}^I$ of a scene from an RGB image sequence $\{\bm{V}_i\}_{i=1}^I$. Our framework consists of a tracking module and a mapping module. The tracking employs a deep flow prior $F$ to estimate the camera poses $\{\bm{S}_i\}_{i=1}^I$ and depth maps $\{\bm{D}_i\}_{i=1}^I$ while the mapping aims to learn per-pixel planar Gaussians to represent the radiance field in the scene. The mapping is conducted on multiple frames in parallel, where we learn Gaussians with camera poses and depth maps, both of which are estimated in the tracking. 

Unlike previous methods, we maintain both depth maps $\{\bm{D}_i\}_{i=1}^I$ and per-pixel Gaussians $\{\bm{G}_i\}_{i=1}^I$ to map the geometry and appearance of a scene, respectively.

\subsection{Tracking with Deep Flow Prior}
\noindent\textbf{Tracking Strategy. }
To improve runtime efficiency, our tracking consists of two threads that run in parallel. One thread tracks key frames while the other tracks regular frames between consecutive key frames. Since treating every frame as a key frame incurs high computational and storage overhead during periodic global bundle adjustment, we perform local and global bundle adjustment only on key frames in one thread, and estimate the camera poses and depth maps of regular frames in the other thread conditioned on the fixed poses and depths of nearby key frames.

\noindent\textbf{Tracking Key Frames. }Our tracking uses local bundle adjustment with a deep flow prior $F$. We index each key frame $\bm{V}_k$ by $k$ and estimate its camera pose $\bm{S}_k$ and depth map $\bm{D}_k$.

We maintain a key frame graph to model the co-visibility between key frames. For a key frame $\bm{V}_k$, a graph is built with $\bm{V}_k$ and its neighboring key frames within a temporal radius of $K=5$, where two key frames $\bm{V}_{k}$ and $\bm{V}_{k'}$ are connected by an edge if they have overlapping fields of view. We keep the depth $\bm{D}_k$ and pose $\bm{S}_k$ learnable during tracking.

For every two key frames $\bm{V}_{k}$ and $\bm{V}_{k'}$ connected by an edge, their feature maps $f_{k}$ and $f_{k'}$ are extracted by a pretrained feature extraction network. We aim to find corresponding points $a^{kk'}$ on $\bm{V}_{k'}$ for pixels $a^{k}$ on $\bm{V}_{k}$ with the deep flow prior $F$. Specifically, we first obtain a projection $\overline{a^{kk'}}$ on $\bm{V}_{k'}$ by back-projecting a pixel $a^{k}$ on $\bm{V}_{k}$ into 3D and reprojecting the resulting 3D point onto $\bm{V}_{k'}$ with current camera poses $\bm{S}_{k}$, $\bm{S}_{k'}$, and depth $\bm{D}_{k}$. $\overline{a^{kk'}}$ may not be accurate since $\bm{S}_{k}$, $\bm{S}_{k'}$, and depth $\bm{D}_{k}$ may not yet be accurately optimized, so we regard $\overline{a^{kk'}}$ as a coarse correspondence. Then, we leverage the flow prior $F$ to refine the correspondence. We follow RAFT~\cite{teed2020raft_recurrentallpairsfield} to model the correlation among features of pixels on feature maps $f_{k}$ and $f_{k'}$, based on which we can obtain correlation features $f_{kk'}$, where $f_{kk'}(\overline{a^{kk'}})$ is the feature of $\overline{a^{kk'}}$. Finally, we use the flow prior to predict a flow correction $\delta$ and confidence $\omega$, i.e., $\delta^{kk'}, \omega^{kk'}=F(f_{kk'}(\overline{a^{kk'}}))$, and determine the correspondence of $a^{k}$ on $\bm{V}_{k'}$ as,

\begin{equation}
\label{Eq:flowGT}
a^{kk'}=\overline{a^{kk'}}+\delta^{kk'}.
\end{equation}

\begin{figure}[t] 
\centering
\includegraphics[width=0.5\linewidth]{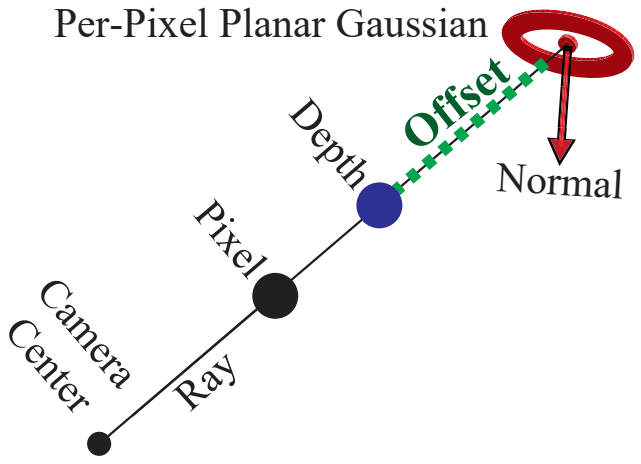}
    \caption{Illustration of a per-pixel planar Gaussian.}
    \label{fig:VTGaussians}
\end{figure} 

\begin{figure}[b]
  \centering
  \includegraphics[width=\linewidth]{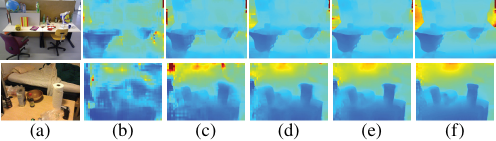} 
  \caption{Visualization of the depth optimization.}
  \label{fig:depth}
\end{figure}

Given a pixel $a^k$ on $\bm{V}_k$ and its correspondence $a^{kk'}$ on $\bm{V}_{k'}$, we perform a bundle adjustment to jointly optimize camera poses $\bm{S}_{k}$, $\bm{S}_{k'}$, and depth $\bm{D}_{k}$ to minimize the reprojection error of $a^k$ on $\bm{V}_{k'}$,

\begin{equation}
\label{Eq:bundleadjustment}
\min_{\bm{S},\bm{D}} \sum_{(k,k')} \sum_{a^k\in \bm{V}_k}\|a^{kk'}-\Pi(\bm{S}_k,\bm{S}_{k'},\bm{D}_k,a^{k})\|^2_{\omega^{kk'}},
\end{equation}
\noindent where $(k,k')$ is a directed edge in the key frame graph, $\omega^{kk'}$ weights the error of each pixel, and $\Pi$ projects a pixel $a^k$ from $\bm{V}_k$ onto another key frame $\bm{V}_{k'}$ using the current camera poses $\bm{S}_k$, $\bm{S}_{k'}$, and depth $\bm{D}_k$. We conduct the local bundle adjustment to optimize all camera poses and depth maps involved in each pair of key frames connected by an edge in the key frame graph. Similarly, global bundle adjustment is periodically performed over key frames to refine camera poses and depth maps of key frames using the above equation. We visualize the optimization with depth maps in Fig.~\ref{fig:depth}. With Fig.~\ref{fig:depth} (a) as input, we show that the depth is progressively refined under the flow prior and multi-view consistency constraints, as shown in Fig.~\ref{fig:depth} (b)-(f).

\noindent\textbf{Tracking Regular Frames. }We estimate the camera poses and depth maps of regular frames using the fixed poses and depth maps of nearby key frames. Specifically, we construct a regular frame graph connecting consecutive regular frames and their bounding key frames with bidirectional edges, as illustrated in Fig.~\ref{fig:Overview}. Using the same objective in Eq.~\ref{Eq:bundleadjustment}, we jointly optimize the camera poses and depth maps of the regular frames while keeping those of the key frames fixed. Once the estimated poses and depth maps are passed to the mapping module, we do not include regular frames in global bundle adjustment. Instead, we discard the regular frame graph and intermediate tracking buffers after each optimization to reduce storage and memory overhead.

\noindent\textbf{Deep Priors. }We extract feature maps with a feature extraction network that follows the architecture of RAFT~\cite{teed2020raft_recurrentallpairsfield} and is pretrained by DROID-SLAM~\cite{teed2021droid}. Moreover, we use the pretrained update network in DROID-SLAM as the flow prior $F$, which iteratively refines the correspondences. Our method differs from DROID-SLAM in the two-thread parallel tracking strategy, which concurrently estimates the camera poses of both key frames and regular frames.

\begin{figure} 
\centering
\includegraphics[width=\linewidth]{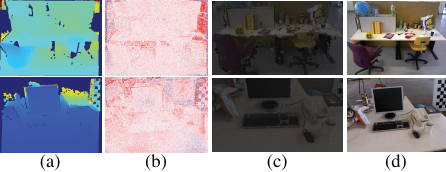}
    \caption{Per-pixel planar Gaussians and offset. (a) Estimated depth. (b) Offset. (c) Per-pixel planar Gaussians. (d) Rendered RGB.}
    \label{fig:2GSvis}
\end{figure}

\subsection{Mapping with Per-Pixel Planar Gaussians} 
\noindent\textbf{Per-Pixel Planar Gaussians. }We introduce per-pixel planar Gaussians to improve rendering quality, reduce peak GPU memory consumption, and speed up the learning of Gaussians in SLAM. As shown in Fig.~\ref{fig:VTGaussians}, we align one planar Gaussian~\cite{Huang2DGS2024} to each pixel of a mapped frame, which produces adequate Gaussians on each frame and enables representing local scene appearance with thin planar primitives. By organizing Gaussians according to their associated frames, we optimize only the Gaussians related to the most recent frames and avoid retaining Gaussians from temporally distant frames in GPU memory. This reduces peak GPU memory consumption compared with methods that maintain a global Gaussian map~\cite{MatsukiCVPR2024_monogs,homeyer2024droidsplat,keetha2024splatam,yugay2023gaussianslam,sandstrom2024splatslam}. Another advantage comes from this design, i.e., the parallel learning of Gaussians from different frames, as shown in Fig.~\ref{fig:Overview}. Since Gaussians on one frame are independent of the ones on other frames, we can accelerate Gaussian optimization in a frame parallel manner. This design efficiently uses limited GPU memory and balances rendering quality, memory consumption, and runtime efficiency. Fig.~\ref{fig:2GSvis} (c) shows the learned planar Gaussians, where each Gaussian is shown as a rectangle whose width and length are its two nonzero scales.

Although we also assign Gaussians to each view like VTGS-SLAM~\cite{Hu2025VTGSSLAM}, each pixel has its own Gaussian and does not share it with others. Moreover, each Gaussian is planar and able to adjust its position along the ray, leading to much better radiance field modeling with many more Gaussians but simpler tracking and mapping.

\begin{figure}[b]
\centering
\includegraphics[width=\linewidth]{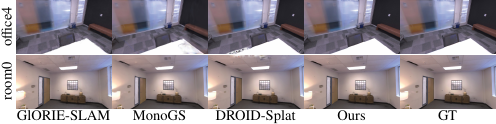}
    \caption{Visual comparisons in rendering on Replica.}
    \label{fig:replicarendering}
\end{figure} 

\noindent\textbf{Mapping with 3DGS Rendering. }We render an RGB image or a depth image by splatting per-pixel planar Gaussians on multiple neighboring frames. On each frame, we learn its Gaussians to achieve the multi-view consistency of the frame itself and its neighboring frames. Specifically, for one frame $\bm{V}_i$, we get the estimated depth $\bm{D}_i$ and camera pose $\bm{S}_i$ from the tracking module. We learn Gaussians $\bm{G}_i$ associated with $\bm{V}_i$ by minimizing the rendering error to the RGB $\bm{V}_i$ and depth $\bm{D}_i$ images on the $i$-th frame and the ones on its neighboring frames, i.e., RGB $\bm{V}_n\in N(\bm{V}_i)$ and depth $\bm{D}_n$.

Moreover, we use an offset $\bm{\beta}_i$ to determine the 3D location of Gaussians $\bm{G}_i$, i.e., $\bm{D}_i+\bm{\beta}_i$, as shown in Fig.~\ref{fig:VTGaussians}. $\bm{\beta}_i$ allows each Gaussian to adjust its location along the ray emitted from the aligned pixel for better rendering quality. Overall, we jointly optimize $\bm{G}_i$ and $\bm{\beta}_i$ below, where the 3D locations of $\bm{G}_i$ are determined by $\bm{D}_i+\bm{\beta}_i$ and camera pose $\bm{S}_i$, $\{\bm{V}_m',\bm{D}_m'\}=\mathrm{splat}(\bm{G}_i,\bm{S}_m)$ are the RGB image and depth map rendered on each frame $\bm{V}_m \in \{\bm{V}_i\}\cup N(\bm{V}_i)$, $L_V^m=\|\bm{V}_m-\bm{V}_m'\|_1$ and $L_D^m=\|\bm{U}_m\odot(\bm{D}_m-\bm{D}_m')\|_1$ are the L1 losses on RGB images and depth maps, $L_S^m$ is the SSIM loss between $\bm{V}_m$ and $\bm{V}_m'$, $\bm{U}_m$ is the mask indicating the area covered by $\bm{G}_i$ on $\bm{V}_m$, and $\rho$, $\tau$, and $\sigma$ are balancing weights.
\begin{equation}
\label{Eq:mappingrendering1}
\min_{\bm{G}_i,\bm{\beta}_i} \ \sum_{\bm{V}_m} \big(\rho L_V^m + \tau L_S^m + \sigma L_D^m\big).
\end{equation}

\begin{table*}[t!]
\centering
    \setlength{\tabcolsep}{0.4mm}
    \small
   \begin{tabular}[t]{l|ccc|ccc|ccc|c|c}
    \toprule
    \textbf{Dataset} & \multicolumn{3}{c}{\textbf{Replica}} & \multicolumn{3}{c}{\textbf{TUM-RGBD}} & \multicolumn{3}{c}{\textbf{ScanNet}} & \multicolumn{1}{c}{\textbf{ScanNet++}} & \multicolumn{1}{c}{\textbf{KITTI}} \\
     \hline
      Method  &  PSNR $\uparrow$ &  SSIM $\uparrow$ &LPIPS $\downarrow$ &  PSNR $\uparrow$ &  SSIM $\uparrow$ &LPIPS $\downarrow$ &  PSNR $\uparrow$ &  SSIM $\uparrow$ &LPIPS $\downarrow$ & PSNR $\uparrow$ & PSNR $\uparrow$ \\
    \hline

\multicolumn{12}{c}{\textbf{\textit{RGBD Input}}} \\
\hline
    NICE-SLAM &24.42& 0.809 & 0.233& 14.86& 0.614 & 0.441 & 17.54 & 0.621 & 0.548 & - & - \\
    Vox-Fusion &24.41 & 0.801 & 0.236 &16.46 & 0.677 &0.471 & 18.17 & 0.673 & 0.504 & - & - \\
    SplaTAM & 34.11 & 0.970 & 0.100 &  22.80 &  0.893& 0.178& 19.14 &  0.716 &  0.358 & 26.71 & - \\
    Gaussian-SLAM & 42.08 & 0.996 & 0.018 & 25.05& 0.929 & 0.168& 27.70 & 0.923 & 0.248 & 30.38 & - \\
    VTGS-SLAM & 43.34 & 0.996 & 0.012 & 30.20 & 0.972 & 0.062 & 31.10 & 0.961 & 0.108 & 32.22 & - \\
     \hline
     \hline
\multicolumn{12}{c}{\textbf{\textit{RGB Input}}} \\
\hline
    GO-SLAM & 22.13 & 0.730 & - & - & - & - & 14.84 & 0.420 & 0.600 & - & - \\
    GlORIE-SLAM  & 31.04 & 0.971 & 0.120 & 22.36 & 0.743 & 0.240 & 22.45 & 0.850 & 0.300 & 19.59 & 15.32 \\
    MonoGS & 31.22 & 0.910 & 0.210 & 18.82 & 0.740 & 0.327 & 18.79 & 0.710 & 0.590 & 17.33 & 10.78 \\
    Photo-SLAM & 33.30 & 0.926 & 0.078 & 20.54 & 0.720 & 0.213 & - & - & - & - & - \\
    Splat-SLAM & 36.45 & 0.950 & 0.060 &  27.06 & 0.860 & 0.153 & 29.48 & 0.850 & 0.180 & - & - \\
    DROID-Splat & 39.47 &\textbf{1.000} & 0.030 &  28.00 & 0.990 & 0.100 &
    27.01 & \textbf{0.999} & 0.169 & 28.10 & 20.24 \\
    \hline
    \hline
   Ours  & \textbf{43.85} & 0.998 & \textbf{0.007} & \textbf{35.67} & \textbf{0.993} & \textbf{0.019} & \textbf{36.69} & 0.988 & \textbf{0.028} & \textbf{35.86} & \textbf{29.30} \\
    \hline
    \end{tabular}
\caption{Rendering performance comparison on Replica, TUM-RGBD, ScanNet, ScanNet++, and KITTI.}
\label{tab:rendering}
\label{Tab:renderscannetpp+kitti}
\end{table*}

\section{Experiments and Analysis}
\subsection{Experimental Setup}
\noindent\textbf{Implementation Details. }
We initialize per-pixel planar Gaussians from the depth map estimated in the tracking module. We also inpaint missing depth values~\cite{Navier-stokesinpainting} from neighboring pixels to provide initial depths, which are further refined along pixel rays via the learned offset $\bm{\beta}_i$. For each mapped frame $\bm{V}_i$, we use its two preceding frames as the neighboring frames, i.e., $N(\bm{V}_i)=\{\bm{V}_{i-1},\bm{V}_{i-2}\}$. During the mapping process, the number of mapping iterations is set to 100 by default. We set $\rho=0.8$, $\tau=0.2$, and $\sigma=1$ in Eq.~\ref{Eq:mappingrendering1} to balance the loss terms. In the tracking module, we set the size of the regular frame graph window to 8 when tracking regular frames. For adding key frames in the tracking module, we set the flow threshold to 4.0 by default. All experiments are conducted on a server with NVIDIA RTX 4090 GPUs. Please refer to our supplementary materials for more details.

\noindent\textbf{Dataset and Metrics. }
We evaluate our method on widely used benchmarks, including Replica~\cite{replica}, TUM-RGBD~\cite{6385773ATERMSE_tumrgbd}, ScanNet~\cite{scannet}, ScanNet++~\cite{yeshwanthliu2023scannetpp}, and KITTI~\cite{Geiger2012CVPRKITTI}. Replica is a synthetic dataset that includes indoor scenes. We use the RGB sequences with ground-truth trajectories provided by~\citet{sucar2021imap}. We also employ real-world datasets, including TUM-RGBD, ScanNet, ScanNet++, and KITTI.

Following previous methods, we evaluate the tracking performance on every frame and the rendering quality on every 5th frame. For rendering, we report PSNR, SSIM~\cite{1284395_ssim}, and LPIPS~\cite{zhang2018unreasonableeffectivenessdeepfeatures_lpips} against the ground-truth images. For tracking, we report the root mean square of the absolute trajectory error (ATE RMSE)~\cite{6385773ATERMSE_tumrgbd}. We also report the depth L1 $[\mathrm{cm}]$ between the rendered depth and the ground-truth depth following~\citet{rosinol2022nerfslam}. Since the scale is undetermined in the monocular setting, we compute the depth L1 after aligning the rendered depth to the ground-truth depth with a per-frame scale and shift estimated by least squares. We mainly evaluate the average results over the scenes of each benchmark, and all results are averaged over 5 runs. Please refer to the supplementary materials for the depth L1 results and per-scene results.

\noindent\textbf{Baselines. }We compare our method with the latest RGB SLAM approaches, primarily focusing on NeRF-based RGB SLAM methods including GO-SLAM~\cite{zhang2023goslam} and GlORIE-SLAM~\cite{zhang2024glorieslamgloballyoptimizedrgbonly}, and 3DGS-based RGB SLAM methods including MonoGS~\cite{MatsukiCVPR2024_monogs}, Photo-SLAM~\cite{hhuang2024photoslam}, Splat-SLAM~\cite{sandstrom2024splatslam}, and DROID-Splat~\cite{homeyer2024droidsplat}. We also include the classical feature-based ORB-SLAM3~\cite{ORBSLAM3_TRO} for tracking comparison. Note that GlORIE-SLAM and Splat-SLAM rely on the monocular depth prior that predicts scale ambiguous depth maps. For completeness, we list RGBD SLAM methods, including NICE-SLAM~\cite{Zhu2021NICESLAM}, ESLAM~\cite{johari-et-al-2023-ESLAM}, Vox-Fusion~\cite{Yang_Li_Zhai_Ming_Liu_Zhang_2022_voxfusion}, SplaTAM~\cite{keetha2024splatam}, GS-SLAM~\cite{yan2023gs}, Gaussian-SLAM~\cite{yugay2023gaussianslam}, and VTGS-SLAM~\cite{Hu2025VTGSSLAM}, for reference.

\begin{figure}[!b] 
\centering
\includegraphics[width=\linewidth]{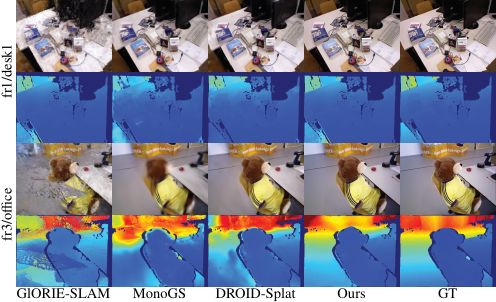}
    \caption{Visual comparisons in rendering on TUM-RGBD.}
    \label{fig:tumrendering}
\end{figure}

\subsection{Evaluations and Analysis}

\noindent\textbf{Comparisons on Replica. }We report our tracking results in Tab.~\ref{Tab:camreplicaperscene}. Without sensor-captured depth as input, RGB SLAM methods usually produce worse results than RGBD SLAM methods. By leveraging a data-driven prior, our method achieves accuracy comparable to the best RGBD-based methods. Compared to RGB SLAM methods, we also achieve the best results, on par with DROID-Splat. It is worth mentioning that monocular depth priors, such as the ones used in NICER-SLAM~\cite{nicerslam}, struggle to handle the issues of scale ambiguity and multi-view consistency among the predicted depth maps. Instead, our flow-based prior provides supervision, based on which we infer the geometry by maximizing the multi-view consistency, leading to more consistent depth maps and more accurate camera poses.

Moreover, we report our mapping performance in Tab.~\ref{tab:rendering}, and we achieve the best rendering performance in PSNR and LPIPS. The comparisons highlight our fitting ability, which can learn and manage adequate Gaussians to focus more on local details. We further show our advantages in visual comparisons in Fig.~\ref{fig:replicarendering}, where we produce fewer artifacts than the latest methods.

\begin{table*}[t]
\centering
\setlength{\tabcolsep}{0.8mm}
\small
    \renewcommand{\arraystretch}{1.1}
\begin{tabular}{lcccccc|cccccccc}
\toprule
Input & \multicolumn{6}{c}{\textbf{RGBD}} & \multicolumn{8}{c}{\textbf{RGB}}   \\
\hline

Method & \begin{tabular}[c]{@{}c@{}}NICE-\\SLAM\end{tabular} & \begin{tabular}[c]{@{}c@{}}Vox-\\Fusion\end{tabular}
 & \begin{tabular}[c]{@{}c@{}}Spla-\\TAM\end{tabular} & \begin{tabular}[c]{@{}c@{}}GS-\\SLAM\end{tabular} & \begin{tabular}[c]{@{}c@{}}Gaussian-\\SLAM\end{tabular} & \begin{tabular}[c]{@{}c@{}}VTGS-\\SLAM\end{tabular}
 & \begin{tabular}[c]{@{}c@{}}ORB-\\SLAM3\end{tabular} & \begin{tabular}[c]{@{}c@{}}GO-\\SLAM\end{tabular} & \begin{tabular}[c]{@{}c@{}}GlORIE-\\SLAM\end{tabular} & \begin{tabular}[c]{@{}c@{}}Mono-\\GS\end{tabular}
 & \begin{tabular}[c]{@{}c@{}}Photo-\\SLAM\end{tabular} & \begin{tabular}[c]{@{}c@{}}Splat-\\SLAM\end{tabular} & \begin{tabular}[c]{@{}c@{}}DROID-\\Splat\end{tabular} & \begin{tabular}[c]{@{}c@{}}Ours\end{tabular} \\

\hline
Replica & 1.95 & 0.65 & 0.36 & 0.50 & 0.31 & \textbf{0.28} & 3.94 & - & 0.35 & 14.54 & 1.09 & 0.35 & \textbf{0.28} & \textbf{0.28} \\
TUM-RGBD & 13.3 & 10.3 & 3.3 & 3.7 & 2.9 & 2.6 & 1.2 & 1.2 & \textbf{1.1} & 4.4 & 1.3 & \textbf{1.1} & \textbf{1.1} & \textbf{1.1} \\
ScanNet & 10.7 & - & 11.9 & - & 15.4 & 11.3 & - & 7.7 & 7.6 & 122.7 & - & 7.6 & 7.3 & \textbf{7.0} \\
\bottomrule
\end{tabular}

\caption{Tracking performance in ATE RMSE [cm] $\downarrow$ on Replica, TUM-RGBD, and ScanNet.}
\label{Tab:camreplicaperscene}
\label{Tab:camtumperscene}
\label{Tab:camscannetperscene}
\end{table*}

\begin{table*}[t]
\centering
\setlength{\tabcolsep}{1.5mm}
\small
    \renewcommand{\arraystretch}{1.1}
\begin{tabular}{lcccc|cccc}
\toprule
Input & \multicolumn{4}{c}{\textbf{RGBD}} & \multicolumn{4}{c}{\textbf{RGB}}   \\
\hline
Method & ESLAM & SplaTAM & Gaussian-SLAM & VTGS-SLAM
 & MonoGS & GlORIE-SLAM & DROID-Splat & Ours \\
\hline
ScanNet++ [cm] & 22.1 & 89.4 & 2.7 & 1.6 & 326.1 & 1.7 & \textbf{1.3} & \textbf{1.3} \\
KITTI [m] & - & - & - & - & 121.30 & 20.53 & 19.74 & \textbf{18.05} \\
\bottomrule
\end{tabular}
\caption{Tracking performance in ATE RMSE $\downarrow$ on ScanNet++ and KITTI.}
\label{Tab:camscannetppperscene}
\label{Tab:camkittiperscene}
\end{table*}

\noindent\textbf{Comparisons on TUM-RGBD. }We report our tracking performance on real scenes in Tab.~\ref{Tab:camtumperscene}. Since the depth maps in the RGBD sequence are not very accurate, RGBD-based SLAM methods, which use depth maps as supervision, report results that are not as good as those of the RGB SLAM methods. Among RGB-based SLAM methods, our mean accuracy over the three scenes is on par with the state-of-the-art methods. We believe that all of these methods reach a performance bottleneck on this benchmark. However, our mapping performance in Tab.~\ref{tab:rendering} is much better than other methods. Specifically, our PSNR is higher than the second best RGB method by 7.67 dB, and is also higher than all RGBD methods. We validate this advantage through visual comparison in Fig.~\ref{fig:tumrendering}, where we show fewer artifacts, richer geometry details, and sharper edges on rendered depth maps. These improvements stem from the thin structure and large number of Gaussians trained with multi-view consistency.

\begin{figure}[!b] 
\centering
\includegraphics[width=\linewidth]{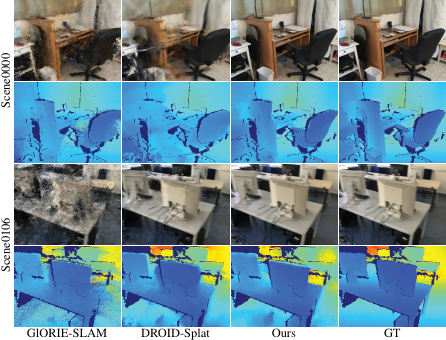}
    \caption{Visual comparisons in rendering on ScanNet.}
    \label{fig:scannetrendering}
\end{figure}

\noindent\textbf{Comparisons on ScanNet. }Our tracking performance achieves the best in numerical comparison in Tab.~\ref{Tab:camscannetperscene}. Similar to TUM-RGBD, the depth maps are also not accurate, but are used as supervision in RGBD SLAM methods. So RGBD methods report worse results than RGB methods, except for MonoGS, for which we report the results obtained by running its official implementation. Moreover, we achieve the best rendering in PSNR and LPIPS in Tab.~\ref{tab:rendering}. Fig.~\ref{fig:scannetrendering} illustrates our improvements in mapping over other methods. Although the scene is complex, our method learns sufficient Gaussians that can approximate the high-frequency appearance in local scenes well. Moreover, our method renders depth maps that recover more accurate geometry with fewer artifacts.

\begin{table*}[t!] 
    \setlength{\tabcolsep}{2.4mm}
    \small
	\centering
\begin{tabular}{lccccc}
\toprule
 & \begin{tabular}[c]{@{}c@{}}Unconstrained\\Ellipsoid Gaussians\end{tabular} 
 & \begin{tabular}[c]{@{}c@{}}Per-pixel Ellipsoid\\Gaussians w/o Offset\end{tabular} 
 & \begin{tabular}[c]{@{}c@{}}Per-pixel Ellipsoid\\Gaussians w/ Offset\end{tabular} 
 & \begin{tabular}[c]{@{}c@{}}Per-pixel Planar\\Gaussians w/o Offset\end{tabular}
 & \begin{tabular}[c]{@{}c@{}}Per-pixel Planar Gaussians\\w/ Offset (Ours)\end{tabular} \\
\midrule
PSNR $\uparrow$ & 22.63 & 28.19 & 31.16 & 33.59 & \textbf{35.67} \\
\bottomrule
\end{tabular}
\caption{Ablation study on Gaussian representations in rendering.}
\label{Tab:ablation_diffgs}
\end{table*}

\begin{table}[t]
\centering
\setlength{\tabcolsep}{0.45mm}
\small
\begin{tabular}{lcccccc}
\toprule
 & \multicolumn{3}{c}{FPS$\uparrow$} & \multicolumn{2}{c}{\#Gaussians} & Peak GPU \\
\cmidrule(lr){2-4}\cmidrule(lr){5-6}
 & Track & Map & Total & Learned & Learnable & (GiB) \\
\midrule
NICE-SLAM     & 0.94  & 0.87  & 0.45 & -      & -      & 12.0 \\
SplaTAM       & 0.37  & 0.20  & 0.13 & 5.8M  & 5.8M  & 18.5 \\
GlORIE-SLAM   & -     & -     & 0.24 & -      & -      & 15.2 \\
MonoGS        & -     & -     & 1.49 & 0.11M & 0.11M & 14.6 \\
DROID-Splat   & -     & -     & 2.08 & 0.25M & 0.25M & 16.3 \\
\midrule
Ours          & 20.52 & 2.90  & 2.72 & 92.2M & 0.23M & 13.7 \\
Ours (8 GPUs) & 22.41 & 19.50 & 7.23 & 92.2M & 1.84M & 17.5 \\
\bottomrule
\end{tabular}
\caption{Memory and running time evaluation on Replica.} 
\label{Tab:memoryandtime}
\end{table}

\begin{table}[t!]
\setlength{\tabcolsep}{0.5mm}
\small
  \centering
\begin{tabular}{lcccc}
\toprule
 & 25$\%$ pixels & 50$\%$ pixels & 75$\%$ pixels  & 100$\%$ pixels (Ours) \\
\midrule
PSNR $\uparrow$ & 26.39 & 31.90 & 33.18 & \textbf{35.67}\\
SSIM $\uparrow$ & 0.946 & 0.986 & 0.988 & \textbf{0.993}\\
LPIPS $\downarrow$ & 0.235 & 0.048 & 0.035 & \textbf{0.019}\\
\bottomrule
\end{tabular}
\caption{Ablation study on the number of Gaussians.} 
\label{Tab:ablation_downsamplegs}
\end{table}

\begin{table}[t]
\centering
\setlength{\tabcolsep}{1.2mm}
\small
\begin{tabular}{lccc}
\toprule
 & w/o priors & w/ rendered depth & Ours \\
\midrule
ATE RMSE [cm]  $\downarrow$ & 92.9 & 1.2 & \textbf{1.1} \\
\bottomrule
\end{tabular}
\caption{Ablation study on deep flow priors and depth initialization for tracking.}
\label{Tab:ablation_deepprior}
\end{table}

\begin{figure}[!b]
\centering
\includegraphics[width=\linewidth]{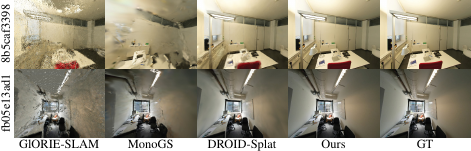}
    \caption{Visual comparisons in rendering on ScanNet++.}
    \label{fig:scannetpprendering}
\end{figure} 

\begin{figure}[!b] 
\centering
\includegraphics[width=\linewidth]{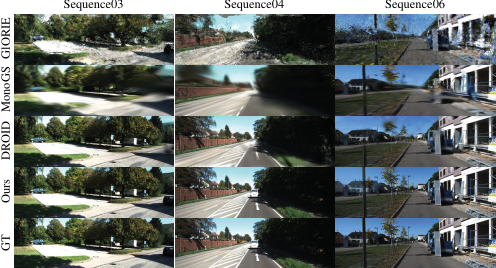}
    \caption{Visual comparisons in rendering on KITTI.}
    \label{fig:kittirendering}
\end{figure}

\noindent\textbf{Comparisons on ScanNet++. }We report tracking results on more indoor scenes in Tab.~\ref{Tab:camscannetppperscene}. Our average accuracy is on par with the best result of DROID-Splat. Moreover, we also achieve the best image rendering in Tab.~\ref{Tab:renderscannetpp+kitti}. Our significant improvements over other methods show great advantages in representing both geometry and appearance in scenes. The comparisons also show the scalability issues of current SLAM methods. These methods cannot scale up to larger scenes, due to the need to maintain all Gaussians during the training. Hence, their performance degrades without enough Gaussians to approximate the complex scenes. Fig.~\ref{fig:scannetpprendering} highlights our advantages in visual comparisons with other methods, where we produce high-fidelity appearances with much fewer artifacts.

\noindent\textbf{Comparisons on KITTI. }We also report our results on large-scale outdoor scenes. These scenes are very challenging, since they usually have large appearance or illumination changes between consecutive frames. Our tracking results in Tab.~\ref{Tab:camkittiperscene} show that our flow prior is robust to the appearance and illumination changes, producing the best average accuracy. Fig.~\ref{fig:kittirendering} and Tab.~\ref{Tab:renderscannetpp+kitti} show our significant improvements in mapping, where our rendering achieves the best quality among all methods. Other 3DGS-based methods maintain a global Gaussian map and can hardly learn 3D Gaussians at the right places within a few iterations per frame, which limits their rendering performance. Instead, our per-pixel Gaussians are initialized at the depth estimated in tracking and only adjust their locations along pixel rays, leading to superior rendering in large-scale scenes.

\subsection{Ablation Studies}
We mainly report our ablation studies on TUM-RGBD.

\noindent\textbf{Gaussian representations. }We highlight the advantages of per-pixel planar Gaussian representations by comparing against several alternatives, including unconstrained ellipsoid Gaussians, per-pixel ellipsoid Gaussians without offset, per-pixel ellipsoid Gaussians with offset, and per-pixel planar Gaussians without offset. Numerical comparisons in Tab.~\ref{Tab:ablation_diffgs} show that planar Gaussians, offset, and per-pixel strategy can contribute to the mapping performance. Unconstrained ellipsoid Gaussians yield the lowest rendering quality, which indicates that constraining Gaussians on pixel rays is important under the limited mapping iterations on each frame.

\noindent\textbf{Mapping in parallel. }Another advantage of per-pixel Gaussians is to conduct mapping in parallel. We can learn Gaussians in each frame to enforce consistency with the current frame and the neighboring frames, which maps the scene with Gaussians on different frames at the same time. This not only speeds up the learning as shown in Tab.~\ref{Tab:memoryandtime}, but also enables our method to scale up to larger scenes.

\noindent\textbf{Number of Gaussians. }Although we report our results by aligning a Gaussian to each pixel, we can also produce good rendering with fewer Gaussians on each frame. Tab.~\ref{Tab:ablation_downsamplegs} shows the impact of the number of Gaussians. We simply assign Gaussians to downsampled pixels. We found that fewer Gaussians degrade the rendering performance, but the degradation does not occur rapidly when there is still a large number of Gaussians in each frame.

\noindent\textbf{Deep Flow Prior. }We highlight the contribution of the deep flow prior by removing its predicted flow correction during tracking (w/o priors) and report the results in Tab.~\ref{Tab:ablation_deepprior}. The severe degradation in accuracy shows that the flow prior provides vital supervision for multi-view consistency in bundle adjustment, ensuring tracking accuracy and robustness. Additionally, feeding the rendered depth from mapping back to the tracking thread as an initialization (w/ rendered depth) does not improve tracking performance.

\noindent\textbf{Runtime Efficiency. }
We demonstrate our advantages in terms of runtime and GPU usage in Tab.~\ref{Tab:memoryandtime}. Compared to vanilla 3DGS~\cite{kerbl3Dgaussians}, anchoring each planar Gaussian to a pixel ray replaces its explicit 3D center with a scalar depth offset and uses two in-plane scales instead of three, reducing per-Gaussian parameter storage by 21.4\%. Meanwhile, by avoiding holding Gaussians in memory during training, our method can learn a larger number of Gaussians to represent the entire scene with higher rendering quality. Furthermore, we retain only a small subset of learned Gaussians on the GPU to ensure multi-view consistency during mapping, so the GPU memory consumption of mapping does not grow with the sequence length. In addition, our design enables frame-parallel Gaussian learning, further accelerating the mapping process.

\section{Conclusion}
We introduce a novel RGB SLAM method for jointly estimating camera poses and scene geometry. Our tracking module successfully estimates accurate camera poses with a deep flow prior and our two-thread design, achieving higher runtime efficiency and lower storage complexity without using sensor-captured depth. We also introduce per-pixel planar Gaussians to represent the radiance field learned in a scene. Our novel representation improves the rendering quality with more Gaussians, the learning efficiency by optimizing in parallel, and the usage of GPU memory. Our numerical and visual evaluations validate all designs and demonstrate superior performance over the latest methods in terms of accuracy and efficiency in tracking, mapping, and robustness.

\section*{Acknowledgments}
This project was partially supported by an NVIDIA academic award, a Richard Barber research award, and a sponsorship from Meta Reality Labs.

\bibliography{papers}

@inproceedings{mildenhall2020nerf,
  title={{NeRF}: Representing Scenes as Neural Radiance Fields for View Synthesis},
  author={Ben Mildenhall and Pratul P. Srinivasan and Matthew Tancik and Jonathan T. Barron and Ravi Ramamoorthi and Ren Ng},
  year={2020},
  booktitle={European Conference on Computer Vision},
}

@InProceedings{Zhu2021NICESLAM,
      author    = {Zhu, Zihan and Peng, Songyou and Larsson, Viktor and Xu, Weiwei and Bao, Hujun and Cui, Zhaopeng and Oswald, Martin R. and Pollefeys, Marc},
      title     = {NICE-SLAM: Neural Implicit Scalable Encoding for SLAM},
      booktitle = {{IEEE} Conference on Computer Vision and Pattern Recognition},
      year      = {2022}
  }

@inproceedings{schoenberger2016sfm,
    author={Sch\"{o}nberger, Johannes Lutz and Frahm, Jan-Michael},
    title={Structure-from-Motion Revisited},
    booktitle={{IEEE} Conference on Computer Vision and Pattern Recognition},
    year={2016},
}

@inproceedings{schoenberger2016mvs,
    author={Sch\"{o}nberger, Johannes Lutz and Zheng, Enliang and Pollefeys, Marc and Frahm, Jan-Michael},
    title={Pixelwise View Selection for Unstructured Multi-View Stereo},
    booktitle={European Conference on Computer Vision},
    year={2016},
}

@article{dai2017bundlefusion,
  title={BundleFusion: Real-time Globally Consistent 3D Reconstruction using On-the-fly Surface Re-integration},
  author={Dai, Angela and Nie{\ss}ner, Matthias and Zoll{\"o}fer, Michael and Izadi, Shahram and Theobalt, Christian},
  journal={ACM Transactions on Graphics},
  year={2017}
}

@article{replica,
  author    = {Julian Straub and
               Thomas Whelan and
               Lingni Ma and
               Yufan Chen and
               Erik Wijmans and
               Simon Green and
               Jakob J. Engel and
               Raul Mur{-}Artal and
               Carl Ren and
               Shobhit Verma and
               Anton Clarkson and
               Mingfei Yan and
               Brian Budge and
               Yajie Yan and
               Xiaqing Pan and
               June Yon and
               Yuyang Zou and
               Kimberly Leon and
               Nigel Carter and
               Jesus Briales and
               Tyler Gillingham and
               Elias Mueggler and
               Luis Pesqueira and
               Manolis Savva and
               Dhruv Batra and
               Hauke M. Strasdat and
               Renzo De Nardi and
               Michael Goesele and
               Steven Lovegrove and
               Richard A. Newcombe},
  title     = {The Replica Dataset: {A} Digital Replica of Indoor Spaces},
  journal   = {CoRR},
  volume    = {abs/1906.05797},
  year      = {2019},
}

@article{scannet,
  author    = {Angela Dai and
               Angel X. Chang and
               Manolis Savva and
               Maciej Halber and
               Thomas A. Funkhouser and
               Matthias Nie{\ss}ner},
  title     = {ScanNet: Richly-annotated 3D Reconstructions of Indoor Scenes},
  journal   = {CoRR},
  volume    = {abs/1702.04405},
  year      = {2017}
}

@article{nicerslam,
  author    = {Zihan Zhu and
               Songyou Peng and
               Viktor Larsson and
               Zhaopeng Cui and
               Martin R. Oswald and
               Andreas Geiger and
               Marc Pollefeys},
  title     = {{NICER-SLAM:} Neural Implicit Scene Encoding for {RGB} {SLAM}},
  journal   = {CoRR},
  volume    = {abs/2302.03594},
  year      = {2023},
  eprinttype = {arXiv},
  eprint    = {2302.03594},
}

@article{teed2021droid,
  title={{DROID-SLAM: Deep Visual SLAM for Monocular, Stereo, and RGB-D Cameras}},
  author={Teed, Zachary and Deng, Jia},
  journal={Advances in neural information processing systems},
  year={2021}
}

@inproceedings{sucar2021imap,
  title={iMAP: Implicit mapping and positioning in real-time},
  author={Sucar, Edgar and Liu, Shikun and Ortiz, Joseph and Davison, Andrew J},
  booktitle={Proceedings of the IEEE/CVF International Conference on Computer Vision},
  pages={6229--6238},
  year={2021}
}

@misc{wang2023coslam,
      title={Co-SLAM: Joint Coordinate and Sparse Parametric Encodings for Neural Real-Time SLAM}, 
      author={Hengyi Wang and Jingwen Wang and Lourdes Agapito},
      year={2023},
      eprint={2304.14377},
      archivePrefix={arXiv},
}

@INPROCEEDINGS{6385773ATERMSE_tumrgbd,
  author={Sturm, Jürgen and Engelhard, Nikolas and Endres, Felix and Burgard, Wolfram and Cremers, Daniel},
  booktitle={2012 IEEE/RSJ International Conference on Intelligent Robots and Systems}, 
  title={A benchmark for the evaluation of RGB-D SLAM systems}, 
  year={2012},
  volume={},
  number={},
  pages={573-580},
  doi={10.1109/IROS.2012.6385773}}

@inproceedings{Yang_Li_Zhai_Ming_Liu_Zhang_2022_voxfusion,  
 title={Vox-Fusion: Dense Tracking and Mapping with Voxel-based Neural Implicit Representation}, 
 url={http://dx.doi.org/10.1109/ismar55827.2022.00066}, 
 DOI={10.1109/ISMAR55827.2022.00066}, 
 booktitle={2022 IEEE International Symposium on Mixed and Augmented Reality (ISMAR)}, 
 author={Yang, Xingrui and Li, Hai and Zhai, Hongjia and Ming, Yuhang and Liu, Yuqian and Zhang, Guofeng}, 
 year={2022}, 
 month={Dec}, 
 language={en-US} 
 }

@inproceedings{sijia2023quantized,
    title={Coordinate Quantized Neural Implicit Representations for Multi-view 3D Reconstruction},
    author={Sijia Jiang and Jing Hua and Zhizhong Han},
    booktitle={{IEEE} International Conference on Computer Vision},
    year={2023}
}

@inproceedings{zhang2023goslam,
    title     = {GO-SLAM: Global Optimization for Consistent 3D Instant Reconstruction},
    author    = {Zhang, Youmin and Tosi, Fabio and Mattoccia, Stefano and Poggi, Matteo},
    booktitle = {Proceedings of the IEEE/CVF International Conference on Computer Vision (ICCV)},
    month     = {October},
    year      = {2023}
  }

@misc{teigen2023rgbd,
      title={RGB-D Mapping and Tracking in a Plenoxel Radiance Field}, 
      author={Andreas L. Teigen and Yeonsoo Park and Annette Stahl and Rudolf Mester},
      year={2023},
      eprint={2307.03404},
      archivePrefix={arXiv},
      primaryClass={cs.CV}
}

@inproceedings{Hu2023LNI-ADFP,
      title = {Learning Neural Implicit through Volume Rendering with Attentive Depth Fusion Priors},
      author = {Hu, Pengchong and Han, Zhizhong},
      booktitle = {Advances in Neural Information Processing Systems (NeurIPS)},
      year = {2023}
    }

@inproceedings{keetha2024splatam,
        title={SplaTAM: Splat, Track \& Map 3D Gaussians for Dense RGB-D SLAM},
        author={Keetha, Nikhil and Karhade, Jay and Jatavallabhula, Krishna Murthy and Yang, Gengshan and Scherer, Sebastian and Ramanan, Deva and Luiten, Jonathon},
        booktitle={Proceedings of the IEEE/CVF Conference on Computer Vision and Pattern Recognition},
        year={2024}
}

@inproceedings{MatsukiCVPR2024_monogs,
  title={{G}aussian {S}platting {SLAM}},
  author={Hidenobu Matsuki and Riku Murai and Paul H. J. Kelly and Andrew J. Davison},
  booktitle={Proceedings of the IEEE/CVF Conference on Computer Vision and Pattern Recognition},
  year={2024}
}

@inproceedings{hhuang2024photoslam,
	title = {Photo-SLAM: Real-time Simultaneous Localization and Photorealistic Mapping for Monocular, Stereo, and RGB-D Cameras},
	author = {Huang, Huajian and Li, Longwei and Cheng Hui and Yeung, Sai-Kit},
	booktitle = {Proceedings of the IEEE/CVF Conference on Computer Vision and Pattern Recognition},
	year = {2024}
}

@inproceedings{yan2023gs,
  author    = {Yan, Chi and Qu, Delin and Xu, Dan and Zhao, Bin and Wang, Zhigang and Wang, Dong and Li, Xuelong},
  title     = {GS-SLAM: Dense Visual SLAM with 3D Gaussian Splatting},
  booktitle = {CVPR},
  year      ={2024},
}

@misc{yugay2023gaussianslam,
      title={Gaussian-SLAM: Photo-realistic Dense SLAM with Gaussian Splatting}, 
      author={Vladimir Yugay and Yue Li and Theo Gevers and Martin R. Oswald},
      year={2023},
      eprint={2312.10070},
      archivePrefix={arXiv},
      primaryClass={cs.CV}
}

@misc{zhu2024_loopsplat,
      title={LoopSplat: Loop Closure by Registering 3D Gaussian Splats}, 
      author={Liyuan Zhu and Yue Li and Erik Sandström and Shengyu Huang and Konrad Schindler and Iro Armeni},
      year={2024},
      eprint={2408.10154},
      archivePrefix={arXiv},
      primaryClass={cs.CV}
}

@article{xu2024grm,
     author    = {Xu, Yinghao and Shi, Zifan and Yifan, Wang and Peng, Sida and Yang, Ceyuan and Shen, Yujun and Wetzstein Gordon},
     title     = {GRM: Large Gaussian Reconstruction Model for Efficient 3D Reconstruction and Generation},
     journal   = {arxiv: 2403.14621},
     year      = {2024},
    }

@article{gslrm2024,
    author={Zhang, Kai and Bi, Sai and Tan, Hao and Xiangli, Yuanbo and Zhao, Nanxuan 
      and Sunkavalli, Kalyan and Xu, Zexiang},
    title     = {GS-LRM: Large Reconstruction Model for 3D Gaussian Splatting},
    journal   = {European Conference on Computer Vision},
    year      = {2024},
}

@misc{gao2024meshbasedgaussiansplattingrealtime,
      title={Mesh-based Gaussian Splatting for Real-time Large-scale Deformation}, 
      author={Lin Gao and Jie Yang and Bo-Tao Zhang and Jia-Mu Sun and Yu-Jie Yuan and Hongbo Fu and Yu-Kun Lai},
      year={2024},
      eprint={2402.04796},
      archivePrefix={arXiv},
      primaryClass={cs.GR},
      url={https://arxiv.org/abs/2402.04796}, 
}

@inproceedings{luiten2023dynamic3dgs,
  title={Dynamic 3D Gaussians: Tracking by Persistent Dynamic View Synthesis},
  author={Luiten, Jonathon and Kopanas, Georgios and Leibe, Bastian and Ramanan, Deva},
  booktitle={3DV},
  year={2024}
}

@misc{seidenschwarz2024dynomoonlinepointtracking,
      title={DynOMo: Online Point Tracking by Dynamic Online Monocular Gaussian Reconstruction}, 
      author={Jenny Seidenschwarz and Qunjie Zhou and Bardienus Duisterhof and Deva Ramanan and Laura Leal-Taixé},
      year={2024},
      eprint={2409.02104},
      archivePrefix={arXiv},
      primaryClass={cs.CV},
      url={https://arxiv.org/abs/2409.02104}, 
}

@article{zakharov2024gh,
    title={Human Hair Reconstruction with Strand-Aligned 3D Gaussians},
    author={Zakharov, Egor and Sklyarova, Vanessa and Black, Michael J and Nam, Giljoo and Thies, Justus and Hilliges, Otmar},
    journal={ArXiv},
    month={Sep}, 
    year={2024} 
}

@Article{kerbl3Dgaussians,
      author       = {Kerbl, Bernhard and Kopanas, Georgios and Leimk{\"u}hler, Thomas and Drettakis, George},
      title        = {3D Gaussian Splatting for Real-Time Radiance Field Rendering},
      journal      = {ACM Transactions on Graphics},
      number       = {4},
      volume       = {42},
      year         = {2023},
}

@inproceedings{Huang2DGS2024,
    title={2D Gaussian Splatting for Geometrically Accurate Radiance Fields},
    author={Huang, Binbin and Yu, Zehao and Chen, Anpei and Geiger, Andreas and Gao, Shenghua},
    publisher = {Association for Computing Machinery},
    booktitle = {SIGGRAPH 2024 Conference Papers},
    year      = {2024},
    doi       = {10.1145/3641519.3657428}
}

@inproceedings{Sandström2023ICCVpointslam,
  author    = {Sandström, Erik and Li, Yue and Van Gool, Luc and R. Oswald, Martin},
  title     = {Point-SLAM: Dense Neural Point Cloud-based SLAM},
  booktitle = {Proceedings of the IEEE/CVF International Conference on Computer Vision (ICCV)},
  year      = {2023}
}

@inproceedings{johari-et-al-2023-ESLAM,
  author = {Johari, M. M. and Carta, C. and Fleuret, F.},
  title = {{ESLAM}: Efficient Dense SLAM System Based on Hybrid Representation of Signed Distance Fields},
  booktitle = {Proceedings of the IEEE international conference on Computer Vision and Pattern Recognition (CVPR)},
  year = {2023},
  type = {Highlight}
}

@ARTICLE{1284395_ssim,
  author={Zhou Wang and Bovik, A.C. and Sheikh, H.R. and Simoncelli, E.P.},
  journal={IEEE Transactions on Image Processing}, 
  title={Image quality assessment: from error visibility to structural similarity}, 
  year={2004},
  volume={13},
  number={4},
  pages={600-612},
  doi={10.1109/TIP.2003.819861}}

@misc{zhang2018unreasonableeffectivenessdeepfeatures_lpips,
      title={The Unreasonable Effectiveness of Deep Features as a Perceptual Metric}, 
      author={Richard Zhang and Phillip Isola and Alexei A. Efros and Eli Shechtman and Oliver Wang},
      year={2018},
      eprint={1801.03924},
      archivePrefix={arXiv},
      primaryClass={cs.CV},
      url={https://arxiv.org/abs/1801.03924}, 
}

@inproceedings{yeshwanthliu2023scannetpp,
  title={ScanNet++: A High-Fidelity Dataset of 3D Indoor Scenes},
  author={Yeshwanth, Chandan and Liu, Yueh-Cheng and Nie{\ss}ner, Matthias and Dai, Angela},
  booktitle = {Proceedings of the International Conference on Computer Vision ({ICCV})},
  year={2023}
}

@misc{ha2024rgbdgsicpslam,
      title={RGBD GS-ICP SLAM}, 
      author={Seongbo Ha and Jiung Yeon and Hyeonwoo Yu},
      year={2024},
      eprint={2403.12550},
      archivePrefix={arXiv},
      primaryClass={cs.CV},
      url={https://arxiv.org/abs/2403.12550}, 
}

@article{slam3r,
  title={SLAM3R: Real-Time Dense Scene Reconstruction from Monocular RGB Videos},
  author={Liu, Yuzheng and Dong, Siyan and Wang, Shuzhe and Yang, Yanchao and Fan, Qingnan and Chen, Baoquan},
  journal={arXiv preprint arXiv:2412.09401},
  year={2024}
}

@article{murai2024_mast3rslam,
        title={{MASt3R-SLAM}: Real-Time Dense {SLAM} with {3D} Reconstruction Priors},
        author={Murai, Riku and Dexheimer, Eric and Davison, Andrew J.},
        journal={arXiv preprint},
        year={2024},
    }

@INPROCEEDINGS{Navier-stokesinpainting,
  author={Bertalmio, M. and Bertozzi, A.L. and Sapiro, G.},
  booktitle={Proceedings of the 2001 IEEE Computer Society Conference on Computer Vision and Pattern Recognition. CVPR 2001}, 
  title={Navier-stokes, fluid dynamics, and image and video inpainting}, 
  year={2001},
  volume={1},
  number={},
  pages={I-I},
  doi={10.1109/CVPR.2001.990497}}

@article{rosinol2022nerfslam,
  title={NeRF-SLAM: Real-Time Dense Monocular SLAM with Neural Radiance Fields},
  author={Rosinol, Antoni and Leonard, John J and Carlone, Luca},
  journal={arXiv preprint arXiv:2210.13641},
  year={2022}
}

@misc{zhang2024glorieslamgloballyoptimizedrgbonly,
      title={GlORIE-SLAM: Globally Optimized RGB-only Implicit Encoding Point Cloud SLAM}, 
      author={Ganlin Zhang and Erik Sandström and Youmin Zhang and Manthan Patel and Luc Van Gool and Martin R. Oswald},
      year={2024},
      eprint={2403.19549},
      archivePrefix={arXiv},
      primaryClass={cs.CV},
      url={https://arxiv.org/abs/2403.19549}, 
}

@article{sandstrom2024splatslam,
  title={Splat-SLAM: Globally Optimized RGB-only SLAM with 3D Gaussians},
  author={Sandstr{\"o}m, Erik and Tateno, Keisuke and Oechsle, Michael and Niemeyer, Michael and Van Gool, Luc and Oswald, Martin R and Tombari, Federico},
  journal={arXiv preprint arXiv:2405.16544},
  year={2024}
}

@misc{homeyer2024droidsplat,
  title={DROID-Splat: Combining end-to-end SLAM with 3D Gaussian Splatting},
  author={Homeyer, Christian and Begiristain, Leon and Schnoerr, Christoph},
  journal={arXiv preprint arXiv:2411.17660},
  year={2024}
}

@inproceedings{Geiger2012CVPRKITTI,
  author = {Andreas Geiger and Philip Lenz and Raquel Urtasun},
  title = {Are we ready for Autonomous Driving? The KITTI Vision Benchmark Suite},
  booktitle = {Conference on Computer Vision and Pattern Recognition (CVPR)},
  year = {2012}
}

@INPROCEEDINGS{5336495ParallelTracking,
  author={Klein, Georg and Murray, David},
  booktitle={2009 8th IEEE International Symposium on Mixed and Augmented Reality}, 
  title={Parallel Tracking and Mapping on a camera phone}, 
  year={2009},
  volume={},
  number={},
  pages={83-86},
  doi={10.1109/ISMAR.2009.5336495}}

@INPROCEEDINGS{kinectfusion,
  author={Newcombe, Richard A. and Izadi, Shahram and Hilliges, Otmar and Molyneaux, David and Kim, David and Davison, Andrew J. and Kohi, Pushmeet and Shotton, Jamie and Hodges, Steve and Fitzgibbon, Andrew},
  booktitle={2011 10th IEEE International Symposium on Mixed and Augmented Reality}, 
  title={KinectFusion: Real-time dense surface mapping and tracking}, 
  year={2011},
  volume={},
  number={},
  pages={127-136},
  doi={10.1109/ISMAR.2011.6092378}}

@article{whelan2016elasticfusion,
  title={ElasticFusion: Real-time dense SLAM and light source estimation},
  author={Whelan, Thomas and Salas-Moreno, Renato F and Glocker, Ben and Davison, Andrew J and Leutenegger, Stefan},
  journal={The International Journal of Robotics Research},
  volume={35},
  number={14},
  pages={1697--1716},
  year={2016},
  publisher={SAGE Publications Sage UK: London, England}
}

@inproceedings{whelan2015elasticfusion,
  title={ElasticFusion: Dense SLAM without a pose graph.},
  author={Whelan, Thomas and Leutenegger, Stefan and Salas-Moreno, Renato F and Glocker, Ben and Davison, Andrew J},
  booktitle={Robotics: science and systems},
  volume={11},
  pages={3},
  year={2015},
  organization={Rome}
}

@article{chen2013scalable,
  title={Scalable real-time volumetric surface reconstruction.},
  author={Chen, Jiawen and Bautembach, Dennis and Izadi, Shahram},
  journal={ACM Trans. Graph.},
  volume={32},
  number={4},
  pages={113--1},
  year={2013}
}

@article{kahler2015very,
  title={Very high frame rate volumetric integration of depth images on mobile devices},
  author={K{\"a}hler, Olaf and Prisacariu, Victor Adrian and Ren, Carl Yuheng and Sun, Xin and Torr, Philip and Murray, David},
  journal={IEEE transactions on visualization and computer graphics},
  volume={21},
  number={11},
  pages={1241--1250},
  year={2015},
  publisher={IEEE}
}

@article{Octree-BasedVolumetricSLAM,   title={Efficient Octree-Based Volumetric SLAM Supporting Signed-Distance and Occupancy Mapping},  url={http://dx.doi.org/10.1109/lra.2018.2792537},  DOI={10.1109/lra.2018.2792537},  journal={IEEE Robotics and Automation Letters},  author={Vespa, Emanuele and Nikolov, Nikolay and Grimm, Marius and Nardi, Luigi and Kelly, Paul H. J. and Leutenegger, Stefan},  year={2018},  month={Mar},  pages={1144–1151},  language={en-US}  }

@article{Octree-basedfusion,   title={Octree-based fusion for realtime 3D reconstruction},  url={http://dx.doi.org/10.1016/j.gmod.2012.09.002},  DOI={10.1016/j.gmod.2012.09.002},  journal={Graphical Models},  author={Zeng, Ming and Zhao, Fukai and Zheng, Jiaxiang and Liu, Xinguo},  year={2013},  month={Apr},  pages={126–136},  language={en-US}  }

@inproceedings{schops2019badslam,
  title={Bad slam: Bundle adjusted direct rgb-d slam},
  author={Schops, Thomas and Sattler, Torsten and Pollefeys, Marc},
  booktitle={Proceedings of the IEEE/CVF Conference on Computer Vision and Pattern Recognition},
  pages={134--144},
  year={2019}
}

@article{zhang2024hislam,
  title={HI-SLAM: Monocular Real-Time Dense Mapping With Hybrid Implicit Fields}, 
  author={Zhang, Wei and Sun, Tiecheng and Wang, Sen and Cheng, Qing and Haala, Norbert},
  journal={IEEE Robotics and Automation Letters},
  year={2024},    
  publisher={IEEE},
  doi={10.1109/LRA.2023.3347131}
}

@misc{lipson2024deeppatchvisualslam,
      title={Deep Patch Visual SLAM}, 
      author={Lahav Lipson and Zachary Teed and Jia Deng},
      year={2024},
      eprint={2408.01654},
      archivePrefix={arXiv},
      primaryClass={cs.CV},
      url={https://arxiv.org/abs/2408.01654}, 
}

@misc{zhou2024modslam-monoculardensemapping,
      title={MoD-SLAM: Monocular Dense Mapping for Unbounded 3D Scene Reconstruction}, 
      author={Heng Zhou and Zhetao Guo and Shuhong Liu and Lechen Zhang and Qihao Wang and Yuxiang Ren and Mingrui Li},
      year={2024},
      eprint={2402.03762},
      archivePrefix={arXiv},
      primaryClass={cs.CV},
      url={https://arxiv.org/abs/2402.03762}, 
}

@misc{peng2024qslam-quadricrepresentationsmonocular,
      title={Q-SLAM: Quadric Representations for Monocular SLAM}, 
      author={Chensheng Peng and Chenfeng Xu and Yue Wang and Mingyu Ding and Heng Yang and Masayoshi Tomizuka and Kurt Keutzer and Marco Pavone and Wei Zhan},
      year={2024},
      eprint={2403.08125},
      archivePrefix={arXiv},
      primaryClass={cs.CV},
      url={https://arxiv.org/abs/2403.08125}, 
}

@article{ORBSLAM3_TRO,
  title={{ORB-SLAM3}: An Accurate Open-Source Library for Visual, Visual-Inertial 
           and Multi-Map {SLAM}},
  author={Campos, Carlos AND Elvira, Richard AND G\'omez, Juan J. AND Montiel, 
          Jos\'e M. M. AND Tard\'os, Juan D.},
  journal={IEEE Transactions on Robotics}, 
  volume={37},
  number={6},
  pages={1874-1890},
  year={2021}
 }

@misc{teed2020raft_recurrentallpairsfield,
      title={RAFT: Recurrent All-Pairs Field Transforms for Optical Flow}, 
      author={Zachary Teed and Jia Deng},
      year={2020},
      eprint={2003.12039},
      archivePrefix={arXiv},
      primaryClass={cs.CV},
      url={https://arxiv.org/abs/2003.12039}, 
}

@InProceedings{Hu2025VTGSSLAM,
                title = {VTGaussian-SLAM: RGBD SLAM for Large Scale Scenes with Splatting View-Tied 3D Gaussians},
                author = {Hu, Pengchong and Han, Zhizhong},
                booktitle = {Proceedings of the 42nd International Conference on Machine Learning},
                year = {2025}
}

@article{maggio2025vggtslam,
  title={VGGT-SLAM: Dense RGB SLAM Optimized on the SL (4) Manifold},
  author={Maggio, Dominic and Lim, Hyungtae and Carlone, Luca},
  journal={arXiv preprint arXiv:2505.12549},
  year={2025}
}

@InProceedings{Hu2026sgadslam,
                title = {SGAD-SLAM: Splatting Gaussians at Adjusted Depth for Better Radiance Fields in RGBD SLAM},
                author = {Hu, Pengchong and Han, Zhizhong},
                booktitle = {Proceedings of the IEEE/CVF Conference on Computer Vision and Pattern Recognition},
                year = {2026}
                }

@inproceedings{zhang2026flashmono,
  title={Flash-Mono: Feed-Forward Accelerated Gaussian Splatting Monocular {SLAM}},
  author={Zicheng Zhang and Ke Wu and Xiangting Meng and Keyu Liu and Jieru Zhao and Wenchao Ding},
  booktitle={The Fourteenth International Conference on Learning Representations},
  year={2026},
  url={https://openreview.net/forum?id=nv3q3crc5D}
}

@inproceedings{jiang2025query,
  title={Query Quantized Neural SLAM},
  author={Jiang, Sijia and Hua, Jing and Han, Zhizhong},
  booktitle={Proceedings of the AAAI Conference on Artificial Intelligence},
  year={2025}
}

@article{jiang2024sensing,
  title={Sensing Surface Patches in Volume Rendering for Inferring Signed Distance Functions},
  author={Jiang, Sijia and Wu, Tong and Hua, Jing and Han, Zhizhong},
  journal={arXiv preprint arXiv:2412.16467},
  year={2024}
}

\clearpage
\twocolumn[{%
  \centering
  \vskip 0.5in
  {\LARGE\bf Supplementary Material for RGB SLAM with Deep Flow Priors\\
   and Per-Pixel Planar Gaussian Representations\par}
  \vskip 0.2in
  {\Large\bf Pengchong Hu, Zhizhong Han\par}
  \vskip 0.2em
  {\normalsize Machine Perception Lab, Wayne State University, Detroit, MI, USA\\
   pchu@wayne.edu, h312h@wayne.edu\par}
  \vskip 0.2in
}]

In this supplementary material, we provide more implementation details, more visualization results, and per-scene numerical results corresponding to the average metrics in the main paper. Please watch our video for a better understanding of our framework and the performance of our approach.

\section{Implementation Details}
\noindent\textbf{Computational Environments. }Our RGB SLAM is implemented in Python with PyTorch framework, and all of our experiments are conducted on a server with an AMD EPYC 9534 64-Core CPU and NVIDIA GeForce RTX 4090 GPUs. 

\begin{figure*}
\centering
\includegraphics[width=\linewidth]{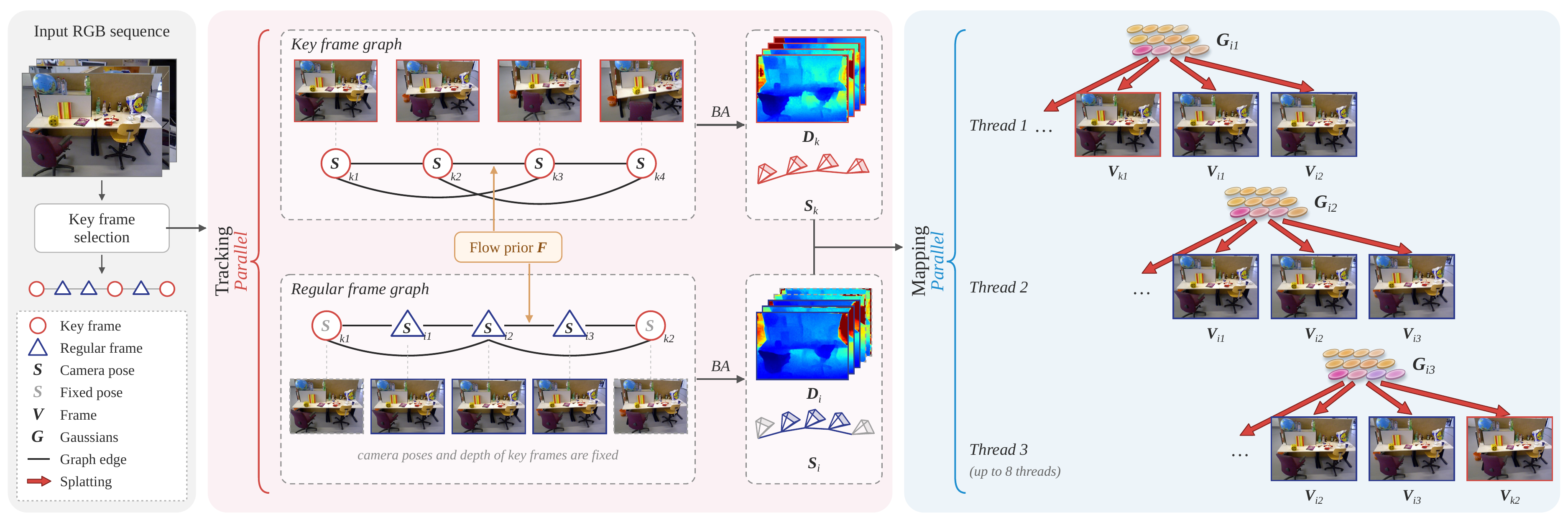}
    \caption{Our RGB SLAM system overview.}
    \label{fig:maptrackschedule}
\end{figure*}

\noindent\textbf{Tracking and Mapping Scheduling. }We illustrate our SLAM system using the flowchart in Fig.~\ref{fig:maptrackschedule}. For each input frame in an RGB sequence, the key frame selection module determines whether to add it as a key frame. Once a new key frame is selected, it is used to construct a local key frame graph. Then we conduct local bundle adjustment to optimize all camera poses and depth maps within the graph. Concurrently, a global bundle adjustment thread runs to refine the estimated camera poses and depth maps across up to 150 key frames. The regular frame tracking thread starts slightly behind the key frame tracking thread, as it relies on the tracked key frames to estimate camera poses and depth maps for the regular frames. With these estimated camera poses and depth maps, a parallel mapping thread then optimizes the per-pixel planar Gaussians for each mapping frame.

\noindent\textbf{Tracking. }In the tracking module, we have two parallel threads to estimate camera poses and depth images corresponding to key frames and regular frames. In the key frames tracking thread, we include local bundle adjustment as a frontend and global bundle adjustment as a backend. For the frontend, we set a flow threshold of 4.0 by default, which is used to decide when to add a new key frame. To compute frame distance when deciding whether to keep a key frame or not, similar to~\citet{teed2021droid}, we also use a weight $\texttt{beta}$ to balance the translation and rotation components of the flow. We set $\texttt{beta}=0.5$ for TUM-RGBD~\cite{6385773ATERMSE_tumrgbd} and $\texttt{beta}=0.7$ for the other datasets. The backend starts after a warmup of 25 frontend steps on TUM-RGBD and 15 on the other datasets, and performs global bundle adjustment every 8 frontend steps over up to 150 recent key frames, and performs a final global bundle adjustment over all key frames after tracking. In the regular frames tracking thread, we estimate the camera poses and depth maps for regular frames given the camera poses and depth maps of neighboring key frames. Here we build a regular frame graph that includes 8 regular frames and neighboring key frames for each regular frame as nodes, connecting the regular frames and neighboring key frames with an edge. We then perform a local bundle adjustment on the regular frame graph to obtain optimized camera poses and depth images for each regular frame in an online manner.

\noindent\textbf{Mapping and Gaussian Initialization. }In the mapping module, we initialize one planar Gaussian, i.e., a 2D surfel~\cite{Huang2DGS2024}, per pixel using the estimated depth $D$. Each surfel is parameterized by its center along the pixel ray, a unit-quaternion rotation, two in-plane scales, an opacity, and a zero-degree spherical harmonics color. Following the initialization method proposed by~\citet{keetha2024splatam}, we compute the initialized radius $r$ for both scales using the following formula:
\begin{equation}
    r = \frac{D}{f},
\end{equation}
where $f$ is the focal length, and the two scales are optimized independently thereafter. For the remaining attributes, the rotation is initialized with a random unit quaternion, the opacity is initialized to $0.5$, and the color is initialized with the RGB value of the corresponding pixel. To optimize the planar Gaussian representation, we set the learning rates as follows: $lr_c=0.0025$ for color, $lr_{ro}=0.001$ for rotation, $lr_{ra}=0.005$ for scale, $lr_{off}=0.01$ for offset, and $lr_{opa}=0.05$ for opacity by default. For each mapping frame, we set the number of optimization iterations to 100 by default. Specifically, during the mapping process, at least 40\% of these iterations are allocated to optimizing the current view.

\noindent\textbf{Drift and Loop Closure. }Camera poses and depth maps of key frames are refined by local bundle adjustment and periodic global bundle adjustment over the most recent key frames. The global bundle adjustment adds edges between key frames according to their inter-frame flow distance, which helps correct drift in small loops when a previously observed region is revisited within the optimization window. Regular frames are constrained by the key frames on both sides, so their tracking does not drift independently and their errors are bounded by those of the enclosing key frames. However, our method does not include explicit place recognition or loop closure, so drift still accumulates in very long trajectories or large loops, such as the outdoor sequences in KITTI. Moreover, corrections from later global bundle adjustments are not propagated to regular frames that have already been tracked, nor to their Gaussians. Since the Gaussians are anchored to individual frames, a pose correction could be applied to each frame-specific Gaussian set as a rigid transformation. We leave explicit loop closure and correction propagation for future work.

\noindent\textbf{Novel View Rendering. }Since our Gaussians are organized per mapping frame, rendering a query view composites the frame-specific Gaussian sets instead of a single global map. Given a query camera pose $\bm{S}_q$, we first select the mapping frames whose camera frustums overlap the frustum of the query view. We then render the Gaussians $\bm{G}_i$ of each selected frame into the query view independently, which produces one color image and one depth image per selected frame. For each pixel, we take the color from the rendering with the smallest depth among the renderings that cover this pixel. In this way, overlapping Gaussian sets do not need to be merged or jointly optimized, and duplicated surfaces from different frames are resolved by the per-pixel depth test.

\section{More Results}
\noindent\textbf{Datasets and Evaluation Protocols. }We report per-scene numerical results that are averaged over 5 runs corresponding to the average metrics in the main paper, and more visualization results to demonstrate the superiority of our method. We ran experiments on several widely used benchmarks, including the synthetic dataset Replica~\cite{replica}, and the real-world datasets: TUM-RGBD~\cite{6385773ATERMSE_tumrgbd}, ScanNet~\cite{scannet}, ScanNet++~\cite{yeshwanthliu2023scannetpp}, and KITTI~\cite{Geiger2012CVPRKITTI}. Replica~\cite{replica} is a synthetic dataset that provides high-fidelity 3D reconstructions of indoor scenes. We use the widely used RGB sequences with precise ground-truth trajectories from eight scenes provided by~\citet{sucar2021imap} to evaluate our SLAM system. In TUM-RGBD~\cite{6385773ATERMSE_tumrgbd}, camera poses were captured using an external motion capture system, whereas ScanNet~\cite{scannet} relies on poses estimated by BundleFusion~\cite{dai2017bundlefusion}, ScanNet++~\cite{yeshwanthliu2023scannetpp} registers its images and obtains accurate camera poses by utilizing laser scanning, and KITTI~\cite{Geiger2012CVPRKITTI} calibrates and synchronizes the captured information with the accurate localization system. We evaluate our method on eight Replica scenes, three TUM-RGBD scenes, six ScanNet scenes, five ScanNet++ sequences ((a) \texttt{b20a261fdf}, (b) \texttt{8b5caf3398}, (c) \texttt{fb05e13ad1}, (d) \texttt{2e74812d00}, (e) \texttt{281bc17764}), and five KITTI scenes to demonstrate state-of-the-art performance. Note that the DSLR-captured sequences in ScanNet++ were not originally designed for SLAM tasks, where the viewpoints can exhibit abrupt large motions. Following prior works~\cite{yugay2023gaussianslam,zhu2024_loopsplat}, we therefore restrict each evaluation to the first 250 frames to maintain consistency.

\begin{figure*}[t]
\centering
\includegraphics[width=0.75\linewidth]{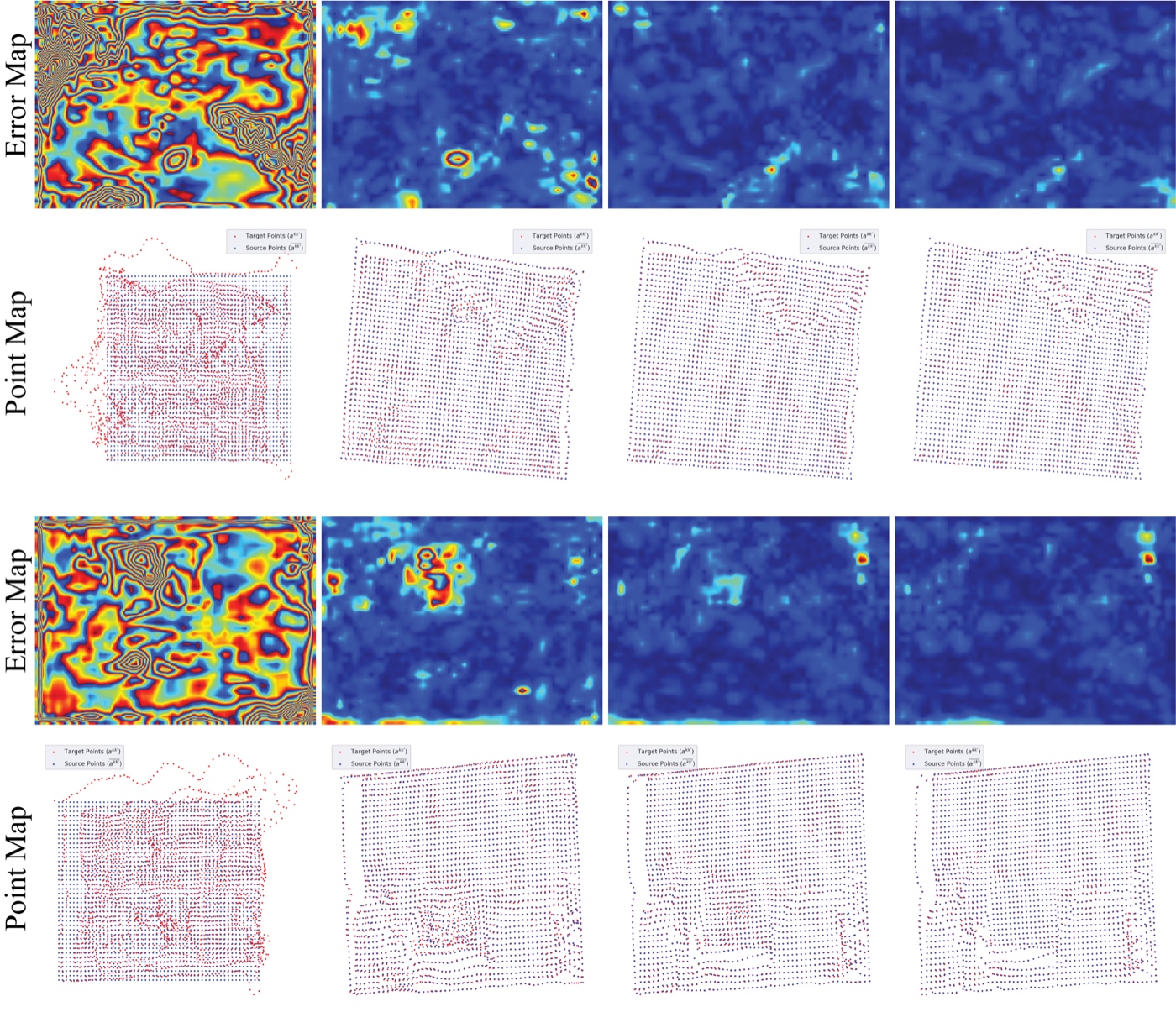}
    \caption{Visualization of the flow correction in bundle adjustment. The error maps measure the scale of the correction from the prior in iterative optimization. We also show points on one view (blue points) align with points on another view (red points). Please watch our video for more comprehensive results.}
    \label{fig:suppdepthflow}
\end{figure*}

\begin{table*}[b]
\setlength{\tabcolsep}{4pt}
    \renewcommand{\arraystretch}{1.2}
  \centering
\begin{tabular}{lccccc|cccc}
\toprule
Input & \multicolumn{5}{c}{\textbf{RGBD}} & \multicolumn{4}{c}{\textbf{RGB}} \\
\hline

Method & \begin{tabular}[x]{@{}c@{}}NICE-\\SLAM\end{tabular} & \begin{tabular}[x]{@{}c@{}}Vox-\\Fusion\end{tabular} 
 & \begin{tabular}[x]{@{}c@{}}Spla-\\TAM\end{tabular} & \begin{tabular}[x]{@{}c@{}}GS-\\SLAM\end{tabular} & \begin{tabular}[x]{@{}c@{}}Gaussian-\\SLAM\end{tabular} 
  & \begin{tabular}[x]{@{}c@{}}Mono-\\GS\end{tabular} 
 & \begin{tabular}[x]{@{}c@{}}Splat-\\SLAM\end{tabular} & \begin{tabular}[x]{@{}c@{}}DROID-\\Splat\end{tabular} & \begin{tabular}[x]{@{}c@{}}Ours\end{tabular} \\

\hline
L1 $\downarrow$& 2.97 & 2.46 & 0.72 & 1.16 & 0.68 & 27.24 & \textbf{2.41} & 3.33 & 6.89 \\
\bottomrule
\end{tabular}
\caption{Reconstruction performance comparisons in Depth L1 $\downarrow [\mathrm{cm}]$ on Replica~\cite{replica}.}
\label{Tab:suppdepthl1replica}
\end{table*}

\begin{table*}
  \centering
  \resizebox{0.85\linewidth}{!}{
\begin{tabular}{llccccccccc}
\toprule
Method & Metric & \texttt{Rm0} & \texttt{Rm1} & \texttt{Rm2} & \texttt{Off0} & \texttt{Off1} & \texttt{Off2} & \texttt{Off3} & \texttt{Off4} & Avg. \\
\midrule
\rowcolor{gray!20}
\multicolumn{11}{l}{\textit{RGB-D Input}} \\
\multirow{3}{*}{NICE-SLAM~\cite{Zhu2021NICESLAM}} 
& PSNR$\uparrow$  & 22.12 & 22.47 & 24.52 & 29.07 & 30.34 & 19.66 & 22.23 & 24.94 & 24.42 \\
& SSIM$\uparrow$  & 0.689 & 0.757 & 0.814 & 0.874 & 0.886 & 0.797 & 0.801 & 0.856 & 0.809 \\
& LPIPS$\downarrow$  & 0.330 & 0.271 & 0.208 & 0.229 & 0.181 & 0.235 & 0.209 & 0.198 & 0.233 \\
\midrule
\multirow{3}{*}{Vox-Fusion~\cite{Yang_Li_Zhai_Ming_Liu_Zhang_2022_voxfusion}} 
& PSNR$\uparrow$  & 22.39 & 22.36 & 23.92 & 27.79 & 29.83 & 20.33 & 23.47 & 25.21 & 24.41 \\
& SSIM$\uparrow$  & 0.683 & 0.751 & 0.798 & 0.857 & 0.876 & 0.794 & 0.803 & 0.847 & 0.801 \\
& LPIPS$\downarrow$  & 0.303 & 0.269 & 0.234 & 0.241 & 0.184 & 0.243 & 0.213 & 0.199 & 0.236 \\
\midrule
\multirow{3}{*}{Point-SLAM~\cite{Sandström2023ICCVpointslam}} 
& PSNR$\uparrow$  & 32.40 & 34.08 & 35.50 & 38.26 & 39.16 & 33.99 & 33.48 & 33.49 & 35.05 \\
& SSIM$\uparrow$  & 0.974 & 0.977 & 0.982 & 0.983 & 0.986 & 0.960 & 0.960 & 0.979 & 0.975 \\
& LPIPS$\downarrow$  & 0.113 & 0.116 & 0.111 & 0.100 & 0.118 & 0.156 & 0.132 & 0.142 & 0.124 \\
\midrule
\multirow{3}{*}{SplaTAM~\cite{keetha2024splatam}} 
& PSNR$\uparrow$  & 32.86 & 33.89 & 35.25 & 38.26 & 39.17 & 31.97 & 29.70 & 31.81 & 34.11 \\
& SSIM$\uparrow$  & 0.98 & 0.97 & 0.98 & 0.98 & 0.98 & 0.97 & 0.95 & 0.95 & 0.97 \\
& LPIPS$\downarrow$  & 0.07 & 0.10 & 0.08 & 0.09 & 0.09 & 0.10 & 0.12 & 0.15 & 0.10 \\
\midrule
\multirow{3}{*}{MonoGS~\cite{MatsukiCVPR2024_monogs}} 
& PSNR$\uparrow$  & 34.83 & 36.43 & 37.49 & 39.95 & 42.09 & 36.24 & 36.70 & 36.07 & 37.50 \\
& SSIM$\uparrow$  & 0.954 & 0.959 & 0.965 & 0.971 & 0.977 & 0.964 & 0.963 & 0.957 & 0.960 \\
& LPIPS$\downarrow$  & 0.068 & 0.076 & 0.075 & 0.072 & 0.055 & 0.078 & 0.065 & 0.099 & 0.070 \\
\midrule
\multirow{3}{*}{Gaussian-SLAM~\cite{yugay2023gaussianslam}} 
& PSNR$\uparrow$ & 38.88 & 41.80 & 42.44 & 46.40 & 45.29 & 40.10 & 39.06 & 42.65 & 42.08 \\
& SSIM$\uparrow$  & 0.993 & 0.996 & 0.996 & 0.998 & 0.997 & 0.997 & 0.997 & 0.997 & 0.996 \\
& LPIPS$\downarrow$  & 0.017 & 0.018 & 0.019 & 0.015 & 0.016 & 0.020 & 0.020 & 0.020 & 0.018 \\
\midrule
\multirow{3}{*}{VTGS-SLAM~\cite{Hu2025VTGSSLAM}} 
& PSNR$\uparrow$  & 39.95 & 43.06 & 43.13 & 46.88 & 47.20 & 42.14 & 40.99 & 43.35 & 43.34 \\
& SSIM$\uparrow$  & 0.992 & 0.996 & 0.996 & 0.998 & 0.997 & 0.996 & 0.996 & 0.996 & 0.996 \\
& LPIPS$\downarrow$ & 0.014 & 0.013 & 0.014 & 0.009 & 0.009 & 0.012 & 0.013 & 0.015 & 0.012 \\
\midrule
\midrule
\rowcolor{gray!20}
\multicolumn{11}{l}{\textit{RGB Input}} \\
\multirow{3}{*}{NICER-SLAM~\cite{nicerslam}} 
& PSNR$\uparrow$  & 25.33 & 23.92 & 26.12 & 28.54 & 25.86 & 21.95 & 26.13 & 25.47 & 25.41 \\
& SSIM$\uparrow$  & 0.751 & 0.771 & 0.831 & 0.866 & 0.852 & 0.820 & 0.856 & 0.865 & 0.827 \\
& LPIPS$\downarrow$  & 0.250 & 0.215 & 0.176 & 0.172 & 0.178 & 0.195 & 0.162 & 0.177 & 0.191 \\
\midrule
\multirow{3}{*}{GO-SLAM~\cite{zhang2023goslam}} 
& PSNR$\uparrow$  & - & - & - & - & - & - & - & - & 22.13 \\
& SSIM$\uparrow$  & - & - & - & - & - & - & - & - & 0.730 \\
& LPIPS$\downarrow$  & - & - & - & - & - & - & - & - & - \\
\midrule
\multirow{3}{*}{GlORIE-SLAM~\cite{zhang2024glorieslamgloballyoptimizedrgbonly}} 
& PSNR$\uparrow$  & 28.49 & 30.09 & 29.98 & 35.88 & 37.15 & 28.45 & 28.54 & 29.73 & 31.04 \\
& SSIM$\uparrow$  & 0.960 & 0.970 & 0.960 & 0.980 & 0.990 & 0.970 & 0.970 & 0.970 & 0.971 \\
& LPIPS$\downarrow$  & 0.130 & 0.130 & 0.140 & 0.090 & 0.080 & 0.150 & 0.110 & 0.150 & 0.120 \\
\midrule
\multirow{3}{*}{MonoGS~\cite{MatsukiCVPR2024_monogs}} 
& PSNR$\uparrow$ & - & - & - & - & - & - & - & - & 31.22 \\
& SSIM$\uparrow$  & - & - & - & - & - & - & - & - & 0.910 \\
& LPIPS$\downarrow$  & - & - & - & - & - & - & - & - & 0.210 \\
\midrule
\multirow{3}{*}{Photo-SLAM~\cite{hhuang2024photoslam}} 
& PSNR$\uparrow$  & 29.77 & 31.30 & 33.18 & 36.99 & 37.59 & 31.79 & 31.62 & 34.17 & 33.30 \\
& SSIM$\uparrow$  & 0.871 & 0.910 & 0.934 & 0.955 & 0.950 & 0.929 & 0.920 & 0.941 & 0.926 \\
& LPIPS$\downarrow$  & 0.106 & 0.083 & 0.067 & 0.061 & 0.062 & 0.091 & 0.086 & 0.072 & 0.078 \\
\midrule
\multirow{3}{*}{Splat-SLAM~\cite{sandstrom2024splatslam}} 
& PSNR$\uparrow$ & 32.25 & 34.31 & 35.95 & 40.81 & 40.64 & 35.19 & 35.03 & 37.40 & 36.45  \\
& SSIM$\uparrow$  & 0.910 & 0.930 & 0.950 & 0.980 & 0.970 & 0.960 & 0.950 & 0.980 & 0.950 \\
& LPIPS$\downarrow$  & 0.100 & 0.090 & 0.060 & 0.050 & 0.050 & 0.070 & 0.060 & 0.040 & 0.060 \\
\midrule
\multirow{3}{*}{DROID-Splat~\cite{homeyer2024droidsplat}} 
& PSNR$\uparrow$  & - & - & - & - & - & - & - & - & 39.47 \\
& SSIM$\uparrow$  & - & - & - & - & - & - & - & - & \textbf{1.000} \\
& LPIPS$\downarrow$ & - & - & - & - & - & - & - & - & 0.030 \\
\midrule
\midrule
\multirow{3}{*}{Ours} 
& PSNR$\uparrow$  & \textbf{39.58} & \textbf{42.27} & \textbf{42.91} & \textbf{47.46} & \textbf{49.02} & \textbf{43.30} & \textbf{42.14} & \textbf{44.10} & \textbf{43.85} \\
& SSIM$\uparrow$  & \textbf{0.994} & \textbf{0.997} & \textbf{0.997} & \textbf{0.999} & \textbf{0.999} & \textbf{0.998} & \textbf{0.998} & \textbf{0.997} & 0.998 \\
& LPIPS$\downarrow$  & \textbf{0.012} & \textbf{0.010} & \textbf{0.008} & \textbf{0.004} & \textbf{0.004} & \textbf{0.006} & \textbf{0.006} & \textbf{0.008} & \textbf{0.007} \\

\bottomrule
\end{tabular}}
\caption{Rendering performance comparisons in PSNR $\uparrow$, SSIM $\uparrow$, and LPIPS $\downarrow$ on Replica~\cite{replica}. Best results among RGB-only methods are highlighted in bold.}
\label{Tab:supprenderreplicaperscene}
\end{table*}

\begin{table*}
  \centering
  \resizebox{0.8\linewidth}{!}{
\begin{tabular}{llcccc}
\toprule
Method & Metric & \texttt{fr1/desk} & \texttt{fr2/xyz} & \texttt{fr3/office} & Avg. \\
\midrule
\rowcolor{gray!20}
\multicolumn{6}{l}{\textit{RGB-D Input}} \\
\multirow{3}{*}{NICE-SLAM~\cite{Zhu2021NICESLAM}} 
& PSNR$\uparrow$  & 13.83 & 17.87 & 12.89 & 14.86 \\
& SSIM$\uparrow$ & 0.569 & 0.718 & 0.554 & 0.614 \\
& LPIPS$\downarrow$ & 0.482 & 0.344 & 0.498 & 0.441 \\
\midrule
\multirow{3}{*}{Vox-Fusion~\cite{Yang_Li_Zhai_Ming_Liu_Zhang_2022_voxfusion}} 
& PSNR$\uparrow$ & 15.79 & 16.32 & 17.27 & 16.46 \\
& SSIM$\uparrow$ & 0.647 & 0.706 & 0.677 & 0.677 \\
& LPIPS$\downarrow$ & 0.523 & 0.433 & 0.456 & 0.471 \\
\midrule
\multirow{3}{*}{Point-SLAM~\cite{Sandström2023ICCVpointslam}} 
& PSNR$\uparrow$ & 13.87 & 17.56 & 18.43 & 16.62 \\
& SSIM$\uparrow$ & 0.627 & 0.708 & 0.754 & 0.696 \\
& LPIPS$\downarrow$ & 0.544 & 0.585 & 0.448 & 0.526 \\
\midrule
\multirow{3}{*}{SplaTAM~\cite{keetha2024splatam}} 
& PSNR$\uparrow$ & 22.00 & 24.50 & 21.90 & 22.80 \\
& SSIM$\uparrow$ & 0.857 & 0.947 & 0.876 & 0.893 \\
& LPIPS$\downarrow$ & 0.232 & 0.100 & 0.202 & 0.178 \\
\midrule
\multirow{3}{*}{Gaussian-SLAM~\cite{yugay2023gaussianslam}} 
& PSNR$\uparrow$  & 24.01 & 25.02 & 26.13 & 25.05 \\
& SSIM$\uparrow$ & 0.924 & 0.924 & 0.939 & 0.929 \\
& LPIPS$\downarrow$  & 0.178 & 0.186 & 0.141 & 0.168 \\
\midrule
\multirow{3}{*}{VTGS-SLAM~\cite{Hu2025VTGSSLAM}} 
& PSNR$\uparrow$ & 27.09 & 33.01 & 30.50 & 30.20 \\
& SSIM$\uparrow$ & 0.959 & 0.982 & 0.974 & 0.972 \\
& LPIPS$\downarrow$ & 0.085 & 0.038 & 0.063 & 0.062 \\
\midrule
\midrule
\rowcolor{gray!20}
\multicolumn{6}{l}{\textit{RGB Input}} \\
\multirow{3}{*}{GlORIE-SLAM~\cite{zhang2024glorieslamgloballyoptimizedrgbonly}} 
& PSNR$\uparrow$ & 20.26 & 25.62 & 21.21 & 22.36\\
& SSIM$\uparrow$ & 0.790 & 0.720 & 0.720 & 0.743\\
& LPIPS$\downarrow$ & 0.310 & 0.090 & 0.320 & 0.240\\
\midrule
\multirow{3}{*}{MonoGS~\cite{MatsukiCVPR2024_monogs}} 
& PSNR$\uparrow$ & 19.67 & 16.17 & 20.63 & 18.82\\
& SSIM$\uparrow$ & 0.730 & 0.720 & 0.770 & 0.740\\
& LPIPS$\downarrow$ & 0.330 & 0.310 & 0.340 & 0.327\\
\midrule
\multirow{3}{*}{Photo-SLAM~\cite{hhuang2024photoslam}} 
& PSNR$\uparrow$ & 20.97 & 21.07 & 19.59 & 20.54\\
& SSIM$\uparrow$ & 0.740 & 0.730 & 0.690 & 0.720\\
& LPIPS$\downarrow$ & 0.230 & 0.170 & 0.240 & 0.213\\
\midrule
\multirow{3}{*}{Splat-SLAM~\cite{sandstrom2024splatslam}} 
& PSNR$\uparrow$ & 25.61 & 29.53 & 26.05 & 27.06 \\
& SSIM$\uparrow$ & 0.840 & 0.900 & 0.840 & 0.860 \\
& LPIPS$\downarrow$ & 0.180 & 0.080 & 0.200 & 0.153 \\
\midrule
\multirow{3}{*}{DROID-Splat~\cite{homeyer2024droidsplat}} 
& PSNR$\uparrow$ & 26.72 & 29.35 & 27.92 & 28.00\\
& SSIM$\uparrow$ & 0.990 & 0.990 & 0.990 & 0.990\\
& LPIPS$\downarrow$ & 0.120 & 0.070 & 0.110 & 0.100\\
\midrule
\midrule
\multirow{3}{*}{Ours} 
& PSNR$\uparrow$ & \textbf{34.73} & \textbf{35.99} & \textbf{36.28} & \textbf{35.67} \\
& SSIM$\uparrow$ & \textbf{0.993} & \textbf{0.992} & \textbf{0.993} & \textbf{0.993} \\
& LPIPS$\downarrow$ & \textbf{0.024} & \textbf{0.014} & \textbf{0.018} & \textbf{0.019} \\

\bottomrule
\end{tabular}}
\caption{Rendering performance comparison in PSNR $\uparrow$, SSIM $\uparrow$, and LPIPS $\downarrow$ on TUM-RGBD~\cite{6385773ATERMSE_tumrgbd}. Best results among RGB-only methods are highlighted in bold.}
\label{Tab:supprendertumperscene}
\end{table*}

\begin{table*}
  \centering
  \resizebox{0.8\linewidth}{!}{
\begin{tabular}{llccccccc}
\toprule
Method & Metric & \texttt{0000} & \texttt{0059} & \texttt{0106} & \texttt{0169} & \texttt{0181} & \texttt{0207} & Avg. \\
\midrule
\rowcolor{gray!20}
\multicolumn{9}{l}{\textit{RGB-D Input}} \\
\multirow{3}{*}{NICE-SLAM~\cite{Zhu2021NICESLAM}} 
& PSNR$\uparrow$ & 18.71 & 16.55 & 17.29 & 18.75 & 15.56 & 18.38 & 17.54 \\
& SSIM$\uparrow$ & 0.641 & 0.605 & 0.646 & 0.629 & 0.562 & 0.646 & 0.621 \\
& LPIPS$\downarrow$ & 0.561 & 0.534 & 0.510 & 0.534 & 0.602 & 0.552 & 0.548 \\
\midrule
\multirow{3}{*}{Vox-Fusion~\cite{Yang_Li_Zhai_Ming_Liu_Zhang_2022_voxfusion}} 
& PSNR$\uparrow$ & 19.06 & 16.38 & 18.46 & 18.69 & 16.75 & 19.66 & 18.17 \\
& SSIM$\uparrow$ & 0.662 & 0.615 & 0.753 & 0.650 & 0.666 & 0.696 & 0.673 \\
& LPIPS$\downarrow$ & 0.515 & 0.528 & 0.439 & 0.513 & 0.532 & 0.500 & 0.504 \\
\midrule
\multirow{3}{*}{Point-SLAM~\cite{Sandström2023ICCVpointslam}} 
& PSNR$\uparrow$ & 21.30 & 19.48 & 16.80 & 18.53 & 22.27 & 20.56 & 19.82 \\
& SSIM$\uparrow$ & 0.806 & 0.765 & 0.676 & 0.686 & 0.823 & 0.750 & 0.751 \\
& LPIPS$\downarrow$ & 0.485 & 0.499 & 0.544 & 0.542 & {0.471} & 0.544 & 0.514 \\
\midrule
\multirow{3}{*}{SplaTAM~\cite{keetha2024splatam}} 
& PSNR$\uparrow$ & 19.33 & 19.27 & 17.73 & 21.97 & 16.76 & 19.8 & 19.14 \\
& SSIM$\uparrow$ & 0.660 & 0.792 & 0.690 & 0.776 & 0.683 & 0.696 & 0.716 \\
& LPIPS$\downarrow$ & 0.438 & 0.289 & 0.376 & 0.281 & 0.420 & 0.341 & 0.358 \\
\midrule
\multirow{3}{*}{Gaussian-SLAM~\cite{yugay2023gaussianslam}} 
& PSNR$\uparrow$ & 28.54 & 26.21 & 26.26 & 28.60 & 27.79 & 28.63 & 27.70 \\
& SSIM$\uparrow$ & 0.926 & 0.934 & 0.926 & 0.917 & 0.922 & 0.914 & 0.923  \\
& LPIPS$\downarrow$ & 0.271 & 0.211 & 0.217 & 0.226 & 0.277 & 0.288 & 0.248 \\
\midrule
\multirow{3}{*}{VTGS-SLAM~\cite{Hu2025VTGSSLAM}} 
& PSNR$\uparrow$ & 31.51 & 30.60 & 31.27 & 32.02 & 29.60 & 31.58 & 31.10 \\
& SSIM$\uparrow$ & 0.957 & 0.974 & 0.975 & 0.962 & 0.954 & 0.946 & 0.961 \\
& LPIPS$\downarrow$ & 0.131 & 0.080 & 0.074 & 0.091 & 0.145 & 0.124 & 0.108 \\
\midrule
\midrule
\rowcolor{gray!20}
\multicolumn{9}{l}{\textit{RGB Input}} \\
\multirow{3}{*}{GO-SLAM~\cite{zhang2023goslam}} 
& PSNR$\uparrow$ & 15.74 & 13.15 & 14.58 & 14.49 & 15.72 & 15.37 & 14.84 \\
& SSIM$\uparrow$ & 0.420 & 0.320 & 0.460 & 0.420 & 0.530 & 0.390 & 0.420 \\
& LPIPS$\downarrow$ & 0.610 & 0.600 & 0.590 & 0.570 & 0.620 & 0.600 & 0.600 \\
\midrule
\multirow{3}{*}{GlORIE-SLAM~\cite{zhang2024glorieslamgloballyoptimizedrgbonly}} 
& PSNR$\uparrow$ & 23.42 & 20.66 & 20.41 & 25.23 & 21.28 & 23.68 & 22.45 \\
& SSIM$\uparrow$ & 0.870 & 0.870 & 0.830 & 0.840 & 0.910 & 0.760 & 0.850 \\
& LPIPS$\downarrow$ & 0.260 & 0.310 & 0.310 & 0.210 & 0.440 & 0.290 & 0.300 \\
\midrule
\multirow{3}{*}{MonoGS~\cite{MatsukiCVPR2024_monogs}} 
& PSNR$\uparrow$ & 16.91 & 19.15 & 18.57 & 20.21 & 19.51 & 18.37 & 18.79 \\
& SSIM$\uparrow$ & 0.620 & 0.690 & 0.740 & 0.740 & 0.750 & 0.700 & 0.710 \\
& LPIPS$\downarrow$ & 0.700 & 0.510 & 0.550 & 0.540 & 0.630 & 0.580 & 0.590 \\
\midrule
\multirow{3}{*}{Splat-SLAM~\cite{sandstrom2024splatslam}} 
& PSNR$\uparrow$ & 28.68 & 27.69 & 27.70 & 31.14 & 31.15 & 30.49 & 29.48 \\
& SSIM$\uparrow$ & 0.830 & 0.870 & 0.860 & 0.870 & 0.840 & 0.840 & 0.850 \\
& LPIPS$\downarrow$ & 0.190 & 0.150 & 0.180 & 0.150 & 0.230 & 0.190 & 0.180 \\
\midrule
\multirow{3}{*}{DROID-Splat~\cite{homeyer2024droidsplat}} 
& PSNR$\uparrow$ & 26.48 & 25.68 & 26.81 & 27.97 & 27.25 & 27.90 & 27.01 \\
& SSIM$\uparrow$ & \textbf{0.999} & \textbf{0.999} & \textbf{0.999} & \textbf{0.999} & \textbf{0.999} & \textbf{0.999} & \textbf{0.999} \\ 
& LPIPS$\downarrow$ & 0.165 & 0.146 & 0.141 & 0.184 & 0.176 & 0.199 & 0.169 \\
\midrule
\midrule
\multirow{3}{*}{Ours} 
& PSNR$\uparrow$ & \textbf{37.23} & \textbf{29.95} & \textbf{38.54} & \textbf{38.31} & \textbf{38.66} & \textbf{37.46} & \textbf{36.69} \\
& SSIM$\uparrow$ & 0.991 & 0.970 & 0.996 & 0.992 & 0.993 & 0.987 & 0.988 \\ 
& LPIPS$\downarrow$ & \textbf{0.023} & \textbf{0.050} & \textbf{0.016} & \textbf{0.023} & \textbf{0.025} & \textbf{0.030} & \textbf{0.028} \\
\bottomrule
\end{tabular}}
\caption{Rendering performance comparison in PSNR $\uparrow$, SSIM $\uparrow$, and LPIPS $\downarrow$ on ScanNet~\cite{scannet}. Best results among RGB-only methods are highlighted in bold.}
\label{Tab:supprenderscannetperscene}
\end{table*}

\begin{table*}
  \centering
  \resizebox{0.8\linewidth}{!}{
\begin{tabular}{lcccccc}
\toprule
Method & \texttt{a} & \texttt{b} & \texttt{c} & \texttt{d} & \texttt{e} & Avg. \\
\rowcolor{gray!20}
\multicolumn{7}{l}{\textit{RGB-D Input}} \\
SplaTAM~\cite{keetha2024splatam} & 28.02 & 27.93 & 29.48 & 19.65 & 28.48 & 26.71 \\
Gaussian-SLAM~\cite{yugay2023gaussianslam} & 30.06 & 30.02 & 31.15 & 28.75 & 31.94 & 30.38  \\
VTGS-SLAM~\cite{Hu2025VTGSSLAM} & 32.84 & 31.02 & 32.44 & 31.43 & 33.38 & 32.22 \\
\midrule
\midrule
\rowcolor{gray!20}
\multicolumn{7}{l}{\textit{RGB Input}} \\
MonoGS~\cite{MatsukiCVPR2024_monogs}
 & 16.42 & 16.72 & 21.34 & 16.60 & 15.57 & 17.33 \\
GlORIE-SLAM~\cite{zhang2024glorieslamgloballyoptimizedrgbonly}
 & 19.34 & 21.22 & 20.38 & 18.87 & 18.16 & 19.59 \\
DROID-Splat~\cite{homeyer2024droidsplat}
 & 28.86 & 29.41 & 28.56 & 26.91 & 26.76 & 28.10 \\
\midrule
\midrule
Ours & \textbf{34.91} & \textbf{35.05} & \textbf{39.33} & \textbf{34.84} & \textbf{35.19} & \textbf{35.86} \\
\bottomrule
\end{tabular}}
\caption{Rendering performance comparison in PSNR $\uparrow$ on ScanNet++~\cite{yeshwanthliu2023scannetpp}. Best results among RGB-only methods are highlighted in bold.}
\label{Tab:supprenderscannetppperscene}
\end{table*}

\begin{table*}
  \centering
  \resizebox{0.8\linewidth}{!}{
\begin{tabular}{lcccccc}
\toprule
Method & \texttt{03} & \texttt{04} & \texttt{06} & \texttt{07} & \texttt{10} & Avg. \\
\midrule
\rowcolor{gray!20}
\multicolumn{7}{l}{\textit{RGB Input}} \\
MonoGS~\cite{MatsukiCVPR2024_monogs}
 &  10.54 & 14.76 & 10.03 & 7.79 & 10.76 & 10.78 \\

GlORIE-SLAM~\cite{zhang2024glorieslamgloballyoptimizedrgbonly}
 & 14.13	& 15.08 & 16.22 & 15.83 & 15.36 & 15.32 \\

DROID-Splat~\cite{homeyer2024droidsplat}
 & 21.81 & 19.90 & 18.87 & 20.11 & 20.52 & 20.24 \\
\midrule
\midrule
Ours & \textbf{29.98} & \textbf{29.33} & \textbf{28.49} & \textbf{29.46} & \textbf{29.23} & \textbf{29.30} \\
\bottomrule
\end{tabular}}
\caption{Rendering performance comparison in PSNR $\uparrow$ on KITTI~\cite{Geiger2012CVPRKITTI}.}
\label{Tab:supprenderkittiperscene}
\end{table*}

\begin{table*}
\setlength{\tabcolsep}{2pt}
  \centering
  \resizebox{0.8\linewidth}{!}{
\begin{tabular}{lccccccccc}
\toprule
Method & \texttt{Rm0} & \texttt{Rm1} & \texttt{Rm2} & \texttt{Off0} & \texttt{Off1} & \texttt{Off2} & \texttt{Off3} & \texttt{Off4} & Avg. \\
\midrule
\rowcolor{gray!20}
\multicolumn{10}{l}{\textit{RGB-D Input}} \\
NICE-SLAM~\cite{Zhu2021NICESLAM} & 1.69 & 2.04 & 1.55 & 0.99 & 0.90 & 1.39 & 3.97 & 3.08 & 1.95 \\
Vox-Fusion~\cite{Yang_Li_Zhai_Ming_Liu_Zhang_2022_voxfusion} & 0.27 & 1.33 & 0.47 & 0.70 & 1.11 & 0.46 & 0.26 & 0.58 & 0.65 \\
SplaTAM~\cite{keetha2024splatam} & 0.31 & 0.40 & 0.29 & 0.47 & 0.27 & 0.29 & 0.32 & 0.55 & 0.36 \\

GS-SLAM~\cite{yan2023gs} & 0.48 & 0.53 & 0.33 & 0.52 & 0.41 & 0.59 & 0.46 & 0.70 & 0.50 \\
Gaussian-SLAM~\cite{yugay2023gaussianslam} & 0.29 & 0.29 & 0.22 & 0.37 & 0.23 & 0.41 & 0.30 & 0.35 & 0.31 \\
VTGS-SLAM~\cite{Hu2025VTGSSLAM} & 0.22 & 0.26 & 0.19 & 0.28 & 0.26 & 0.34 & 0.25 & 0.43 & 0.28 \\
GS-ICP SLAM~\cite{ha2024rgbdgsicpslam} & 0.15 & 0.16 & 0.11 & 0.18 & 0.12 & 0.17 & 0.16 & 0.21 & 0.16 \\

\midrule
\midrule
\rowcolor{gray!20}
\multicolumn{10}{l}{\textit{RGB Input}} \\
ORB-SLAM3~\cite{ORBSLAM3_TRO} & - & - & - & - & - & - & - & - & 3.94 \\
SLAM3R~\cite{slam3r} & 4.62 & 5.95 & 5.46 & 10.96 & 7.18 & 5.85 & 5.27 & 16.33 & 7.70 \\
GlORIE-SLAM~\cite{zhang2024glorieslamgloballyoptimizedrgbonly} & 0.31 & 0.37 & \textbf{0.20} & 0.29 & \textbf{0.28} & 0.45 & 0.45 & 0.44 & 0.35  \\
MonoGS~\cite{MatsukiCVPR2024_monogs} & - & - & - & - & - & - & - & - & 14.54 \\
Photo-SLAM~\cite{hhuang2024photoslam} & 0.35 & 1.18 & 0.23 & 0.58 & 0.32 & 5.03 & 0.47 & 0.58 & 1.09  \\
Splat-SLAM~\cite{sandstrom2024splatslam} & 0.31 & 0.37 & \textbf{0.20} & 0.29 & \textbf{0.28} & 0.45 & 0.45 & 0.44 & 0.35  \\
DROID-Splat~\cite{homeyer2024droidsplat} & \textbf{0.27} & 0.26 & \textbf{0.20} & \textbf{0.20} & \textbf{0.28} & 0.29 & \textbf{0.34} & \textbf{0.40} & \textbf{0.28} \\
\midrule
\midrule
Ours & 0.28 & \textbf{0.25} & \textbf{0.20} & \textbf{0.20} & 0.30 & \textbf{0.28} & 0.36 & \textbf{0.40} & \textbf{0.28} \\

\bottomrule
\end{tabular}}
\caption{Tracking performance comparisons in ATE RMSE $\downarrow [\mathrm{cm}]$ on Replica~\cite{replica}. Best results among RGB-only methods are highlighted in bold.}
\label{Tab:suppcamreplicaperscene}
\end{table*}

\begin{table*}
\centering
  \resizebox{0.8\linewidth}{!}{
\begin{tabular}{lcccc}
\toprule
Method & \texttt{fr1/desk} & \texttt{fr2/xyz} & \texttt{fr3/office} & Avg. \\
\midrule
\rowcolor{gray!20}
\multicolumn{5}{l}{\textit{RGB-D Input}} \\

NICE-SLAM~\cite{Zhu2021NICESLAM} & 4.3 & 31.7 & 3.9 & 13.3 \\
Vox-Fusion~\cite{Yang_Li_Zhai_Ming_Liu_Zhang_2022_voxfusion} & 3.5 & 1.5 & 26.0 & 10.3 \\
SplaTAM~\cite{keetha2024splatam} & 3.4 & 1.2 & 5.2 & 3.3 \\ 
GS-SLAM~\cite{yan2023gs} & 3.3 & 1.3 & 6.6 & 3.7 \\
Gaussian-SLAM~\cite{yugay2023gaussianslam} & 2.6 & 1.3 & 4.6 & 2.9 \\
VTGS-SLAM~\cite{Hu2025VTGSSLAM} & 2.4 & 1.1 & 4.4 & 2.6 \\
GS-ICP SLAM~\cite{ha2024rgbdgsicpslam} & 2.7 & 1.8 & 2.7 & 2.4 \\
\midrule
\midrule
\rowcolor{gray!20}
\multicolumn{5}{l}{\textit{RGB Input}} \\
ORB-SLAM3~\cite{ORBSLAM3_TRO} & \textbf{1.5} & 0.7 & 1.4 & 1.2 \\
DPV-SLAM~\cite{lipson2024deeppatchvisualslam} & 1.8 & 1.0 & - & - \\
GO-SLAM~\cite{zhang2023goslam} & 1.6 & 0.6 & 1.5 & 1.2 \\
GlORIE-SLAM~\cite{zhang2024glorieslamgloballyoptimizedrgbonly} & 1.6 & \textbf{0.2} & 1.4 & \textbf{1.1} \\
MonoGS~\cite{MatsukiCVPR2024_monogs} & 4.2 & 4.8 & 4.4 & 4.4 \\
MoD-SLAM~\cite{zhou2024modslam-monoculardensemapping} & \textbf{1.5} & 0.7 & \textbf{1.1} & \textbf{1.1} \\
Photo-SLAM~\cite{hhuang2024photoslam} & \textbf{1.5} & 1.0 & 1.3 & 1.3 \\
Splat-SLAM~\cite{sandstrom2024splatslam} & 1.6 & \textbf{0.2} & 1.4 & \textbf{1.1} \\
DROID-Splat~\cite{homeyer2024droidsplat} & 1.6 & \textbf{0.2} & 1.6 & \textbf{1.1} \\
MASt3R-SLAM~\cite{murai2024_mast3rslam} & 1.6 & 0.4 & 3.0 & 1.7 \\
VGGT-SLAM~\cite{maggio2025vggtslam} & 2.3 & 0.9 & 19.9 & 7.7 \\
\midrule
\midrule

Ours & \textbf{1.5} & 0.3 & 1.4 & \textbf{1.1} \\ 
\bottomrule
\end{tabular}
}
\caption{Tracking performance in ATE RMSE $\downarrow [\mathrm{cm}]$ on TUM-RGBD~\cite{6385773ATERMSE_tumrgbd}. Best results among RGB-only methods are highlighted in bold.}
\label{Tab:suppcamtumperscene}
\end{table*}

\begin{table*}
\centering
  \centering
  \resizebox{0.8\linewidth}{!}{
\begin{tabular}{lccccccc}
\toprule
Method & \texttt{0000} & \texttt{0059} & \texttt{0106} & \texttt{0169} & \texttt{0181} & \texttt{0207} & Avg. \\
\midrule
\rowcolor{gray!20}
\multicolumn{8}{l}{\textit{RGB-D Input}} \\
NICE-SLAM~\cite{Zhu2021NICESLAM} & 12.0 & 14.0 & 7.9 & 10.9 & 13.4 & 6.2 & 10.7 \\
ESLAM~\cite{johari-et-al-2023-ESLAM} & 7.3 & 8.5 & 7.5 & 6.5 & 9.0 & 5.7 & 7.4 \\
SplaTAM~\cite{keetha2024splatam} & 12.8 & 10.1 & 17.7 & 12.1 & 11.1 & 7.5 & 11.9  \\ 
Gaussian-SLAM~\cite{yugay2023gaussianslam} & 24.8 & 8.6 & 11.3 & 14.6 & 18.7 & 14.4 & 15.4 \\
VTGS-SLAM~\cite{Hu2025VTGSSLAM} & 17.8 & 8.7 & 11.8 & 10.5 & 10.6 & 8.6 & 11.3\\
\midrule
\midrule
\rowcolor{gray!20}
\multicolumn{8}{l}{\textit{RGB Input}} \\
GO-SLAM~\cite{zhang2023goslam} & 5.9 & 8.3 & 8.1 & 8.4 & 8.3 & \textbf{6.9} & 7.7 \\
HI-SLAM~\cite{zhang2024hislam} & 6.4 & \textbf{7.2} & \textbf{6.5} & 8.5 & 7.6 & 8.4 & 7.4 \\
Q-SLAM~\cite{peng2024qslam-quadricrepresentationsmonocular} & 5.8 & 8.5 & 8.4 & 8.7 & 8.8 & - & - \\
GlORIE-SLAM~\cite{zhang2024glorieslamgloballyoptimizedrgbonly} & 5.5 & 9.1 & 7.0 & 8.2 & 8.3 & 7.5 & 7.6 \\
MonoGS~\cite{MatsukiCVPR2024_monogs} & 149.2 & 96.8 & 155.5 & 140.3 & 92.6 & 101.9 & 122.7 \\
Splat-SLAM~\cite{sandstrom2024splatslam} & 5.5 & 9.1 & 7.0 & 8.2 & 8.3 & 7.5 & 7.6 \\
DROID-Splat~\cite{homeyer2024droidsplat} & \textbf{5.3} & 8.6 & 6.8 & 8.3 & 7.4 & 7.4 & 7.3 \\
\midrule
\midrule
Ours & 5.7 & 8.3 & 6.7 & \textbf{7.4} & \textbf{6.9} & 7.0 & \textbf{7.0}\\

\bottomrule
\end{tabular}
}
\caption{Tracking performance in ATE RMSE $\downarrow [\mathrm{cm}]$ on ScanNet~\cite{scannet}. Best results among RGB-only methods are highlighted in bold.}
\label{Tab:suppcamscannetperscene}

\end{table*}

\begin{table*}
  \centering
  \resizebox{0.8\linewidth}{!}{
\begin{tabular}{lcccccc}
\toprule
Method & \texttt{a} & \texttt{b} & \texttt{c} & \texttt{d} & \texttt{e} & Avg. \\
\midrule
\rowcolor{gray!20}
\multicolumn{7}{l}{\textit{RGB-D Input}} \\
ESLAM~\cite{johari-et-al-2023-ESLAM} & 25.2 & 2.2 & 27.0 & 20.9 & 35.5 & 22.1 \\
SplaTAM~\cite{keetha2024splatam} & 1.5 & 0.6 & 0.3 & 443.1 & 1.6 & 89.4  \\ 
Gaussian-SLAM~\cite{yugay2023gaussianslam} & 1.4 & 6.0 & 2.7 & 2.4 & 1.0 & 2.7 \\
VTGS-SLAM~\cite{Hu2025VTGSSLAM} & 2.8 & 1.5 & 1.0 & 1.2 & 1.3 & 1.6 \\
\midrule
\midrule
\rowcolor{gray!20}
\multicolumn{7}{l}{\textit{RGB Input}} \\
MonoGS~\cite{MatsukiCVPR2024_monogs} & 349.5 & 345.1 & 162.7 & 474.9 & 298.2 & 326.1 \\ 
GlORIE-SLAM~\cite{zhang2024glorieslamgloballyoptimizedrgbonly} & 2.5  &  1.8  &  0.7  &  \textbf{1.1}  &  2.5  &  1.7 \\
DROID-Splat~\cite{homeyer2024droidsplat} & 1.6  &  \textbf{1.5}  &  \textbf{0.5}  &  1.2  &  \textbf{1.7}  &  \textbf{1.3} \\

\midrule
\midrule
Ours & \textbf{1.5} & \textbf{1.5} & \textbf{0.5} & 1.2 & 1.8 & \textbf{1.3} \\

\bottomrule
\end{tabular}
}
\caption{Tracking performance in ATE RMSE $\downarrow [\mathrm{cm}]$ on ScanNet++~\cite{yeshwanthliu2023scannetpp}. Best results among RGB-only methods are highlighted in bold.}
\label{Tab:suppcamscannetppperscene}
\end{table*}

\begin{table*}
  \centering
  \resizebox{0.8\linewidth}{!}{
\begin{tabular}{lcccccc}
\toprule
Method & \texttt{03} & \texttt{04} & \texttt{06} & \texttt{07} & \texttt{10} & Avg. \\
\midrule
MonoGS~\cite{MatsukiCVPR2024_monogs} & 98.98 & 18.09 & 160.40 & 35.05 & 293.98 & 121.30\\ 
GlORIE-SLAM~\cite{zhang2024glorieslamgloballyoptimizedrgbonly} & 4.09 & 10.32 & 47.55 & \textbf{22.47} & 18.20 & 20.53 \\
DROID-Splat~\cite{homeyer2024droidsplat} & 3.01 & \textbf{0.50} & 52.53 & 25.32 & 17.34 &  19.74 \\

\midrule
Ours &  \textbf{2.88} & 0.59 & \textbf{45.15} & 24.90 & \textbf{16.74} & \textbf{18.05} \\

\bottomrule
\end{tabular}
}
\caption{Tracking performance in ATE RMSE $\downarrow [\mathrm{m}]$ on KITTI~\cite{Geiger2012CVPRKITTI}. }
\label{Tab:suppcamkittiperscene}
\end{table*}

\noindent\textbf{Per-Scene Quantitative Comparisons. }Numerically, we present per-scene rendering results on Replica~\cite{replica} in Tab.~\ref{Tab:supprenderreplicaperscene}, on TUM-RGBD~\cite{6385773ATERMSE_tumrgbd} in Tab.~\ref{Tab:supprendertumperscene}, on ScanNet~\cite{scannet} in Tab.~\ref{Tab:supprenderscannetperscene}, on ScanNet++~\cite{yeshwanthliu2023scannetpp} in Tab.~\ref{Tab:supprenderscannetppperscene}, and on KITTI~\cite{Geiger2012CVPRKITTI} in Tab.~\ref{Tab:supprenderkittiperscene}. Our per-scene results in the above comparisons show that our method can provide high-quality and robust rendering results compared to the latest methods. We also report camera tracking results on Replica~\cite{replica} in Tab.~\ref{Tab:suppcamreplicaperscene}, on TUM-RGBD~\cite{6385773ATERMSE_tumrgbd} in Tab.~\ref{Tab:suppcamtumperscene}, on ScanNet~\cite{scannet} in Tab.~\ref{Tab:suppcamscannetperscene}, on ScanNet++~\cite{yeshwanthliu2023scannetpp} in Tab.~\ref{Tab:suppcamscannetppperscene}, and on KITTI~\cite{Geiger2012CVPRKITTI} in Tab.~\ref{Tab:suppcamkittiperscene}. Our method achieves comparable tracking performance across all scenes in Replica to the latest methods. In addition, on TUM-RGBD, recent foundation model-based methods~\cite{murai2024_mast3rslam, maggio2025vggtslam} do not improve tracking accuracy, especially on longer sequences like \texttt{fr3/office}. 

\begin{figure*}
\centering
\includegraphics[width=\linewidth]{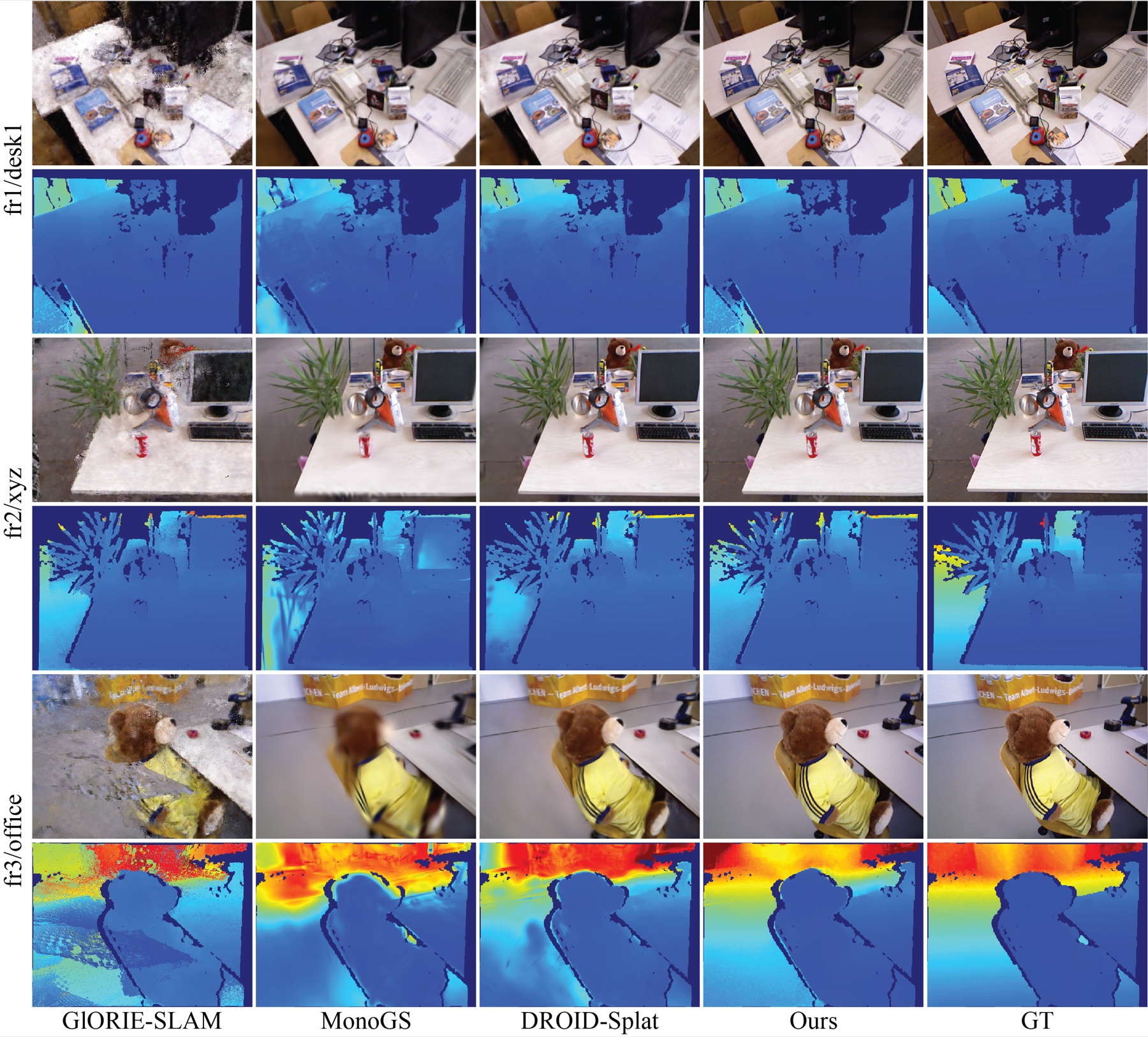}
    \caption{Visual comparisons in rendering on TUM-RGBD~\cite{6385773ATERMSE_tumrgbd}. Please watch our video for more comprehensive results.}
    \label{fig:supptumrendering}
\end{figure*}

\begin{figure*}
\centering
\includegraphics[width=0.8\linewidth]{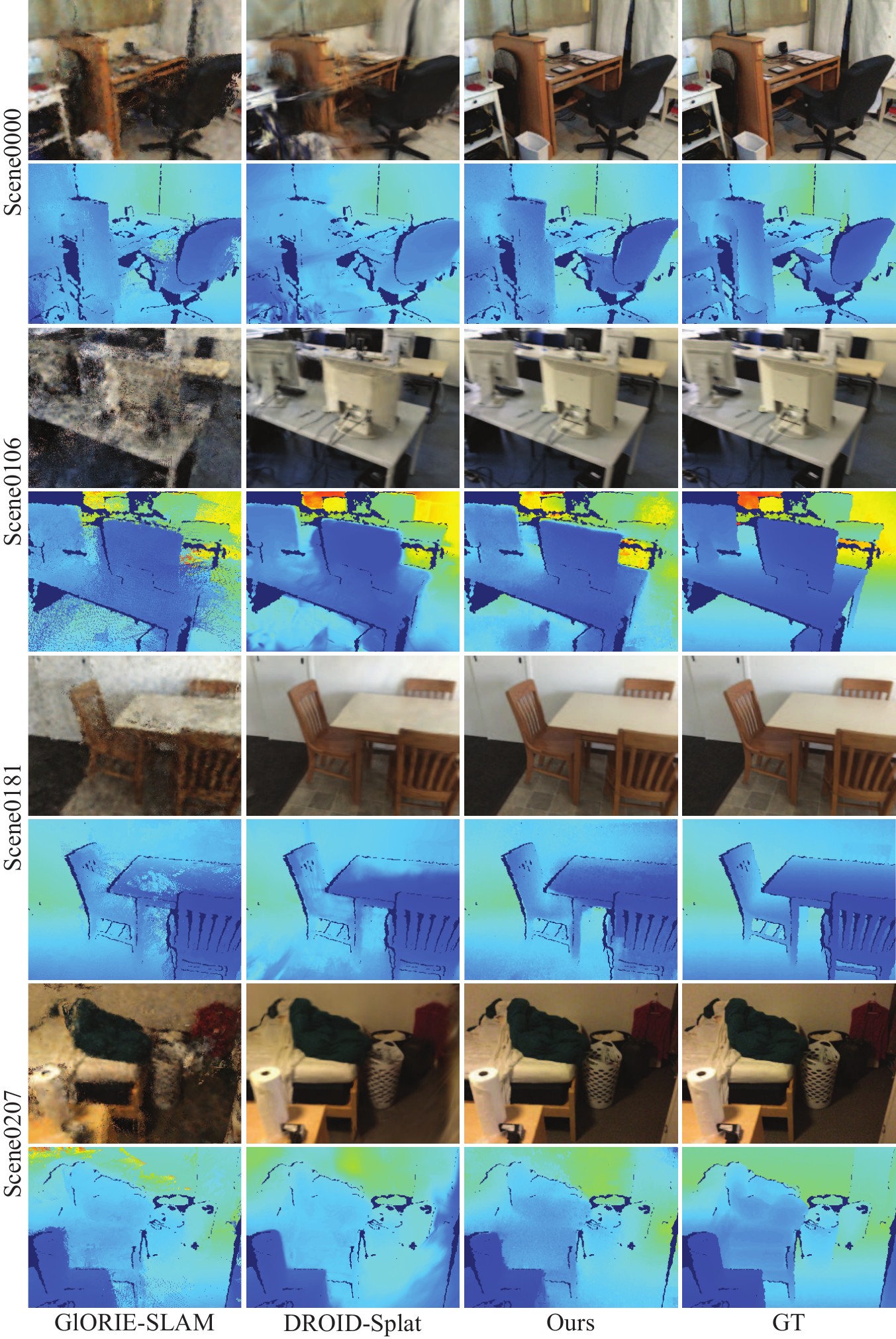}
    \caption{Visual comparisons in rendering on ScanNet~\cite{scannet}. Please watch our video for more comprehensive results.}
    \label{fig:suppscannetrendering}
\end{figure*}

\noindent\textbf{Depth L1 Evaluation. }Following the previous works~\cite{sandstrom2024splatslam,homeyer2024droidsplat}, we report the Depth L1 $[\mathrm{cm}]$ to evaluate the error between the rendered depth and the ground truth depth on Replica. We found that our mapping with per-pixel planar Gaussians cannot achieve as low a Depth L1 error as DROID-Splat and Splat-SLAM. Note that Splat-SLAM~\cite{sandstrom2024splatslam} relies on a monocular depth prior in its pipeline, and DROID-Splat~\cite{homeyer2024droidsplat} infers depth more accurately with constraints from views across the whole scene while ours just uses neighboring views to train Gaussians, which limits our capability of improving the depth rendering. The rendered depth visualizations in Fig.~\ref{fig:supptumrendering} and Fig.~\ref{fig:suppscannetrendering} demonstrate the superiority of our method on real-world datasets.

\begin{figure*}
\centering
\includegraphics[width=\linewidth]{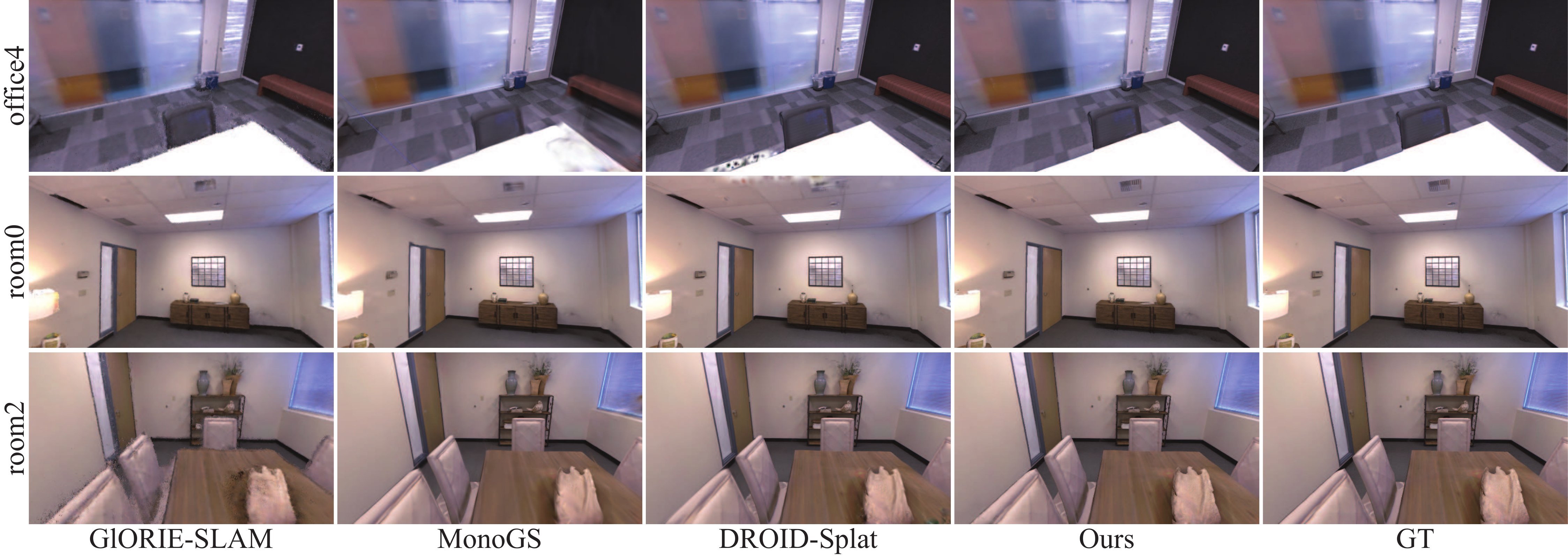}
    \caption{Visual comparisons in rendering on Replica~\cite{replica}. Please watch our video for more comprehensive results.}
    \label{fig:suppreplicarendering}
\end{figure*}

\begin{figure*}
\centering
\includegraphics[width=\linewidth]{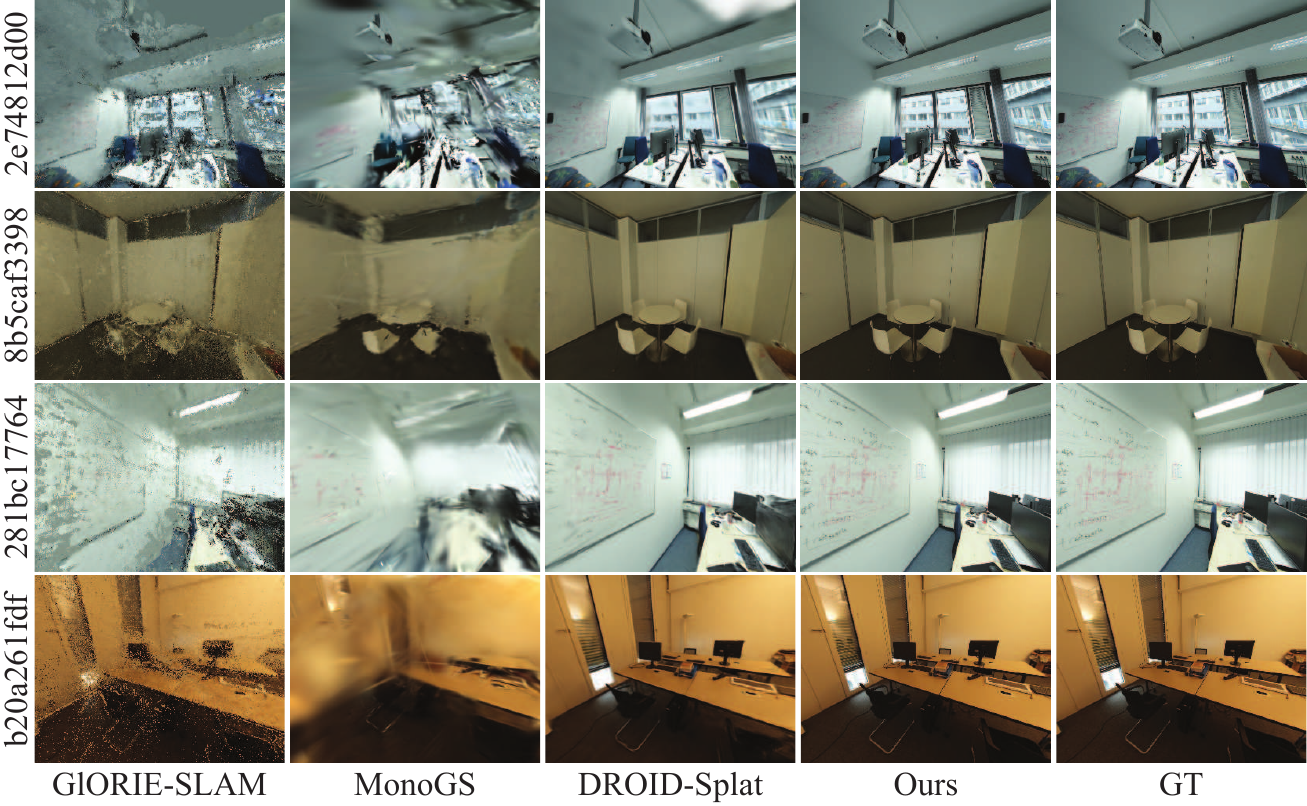}
    \caption{Visual comparisons in rendering on ScanNet++~\cite{yeshwanthliu2023scannetpp}. Please watch our video for more comprehensive results.}
    \label{fig:suppscannetpprendering}
\end{figure*}

\begin{figure*}
\centering
\includegraphics[width=0.7\linewidth]{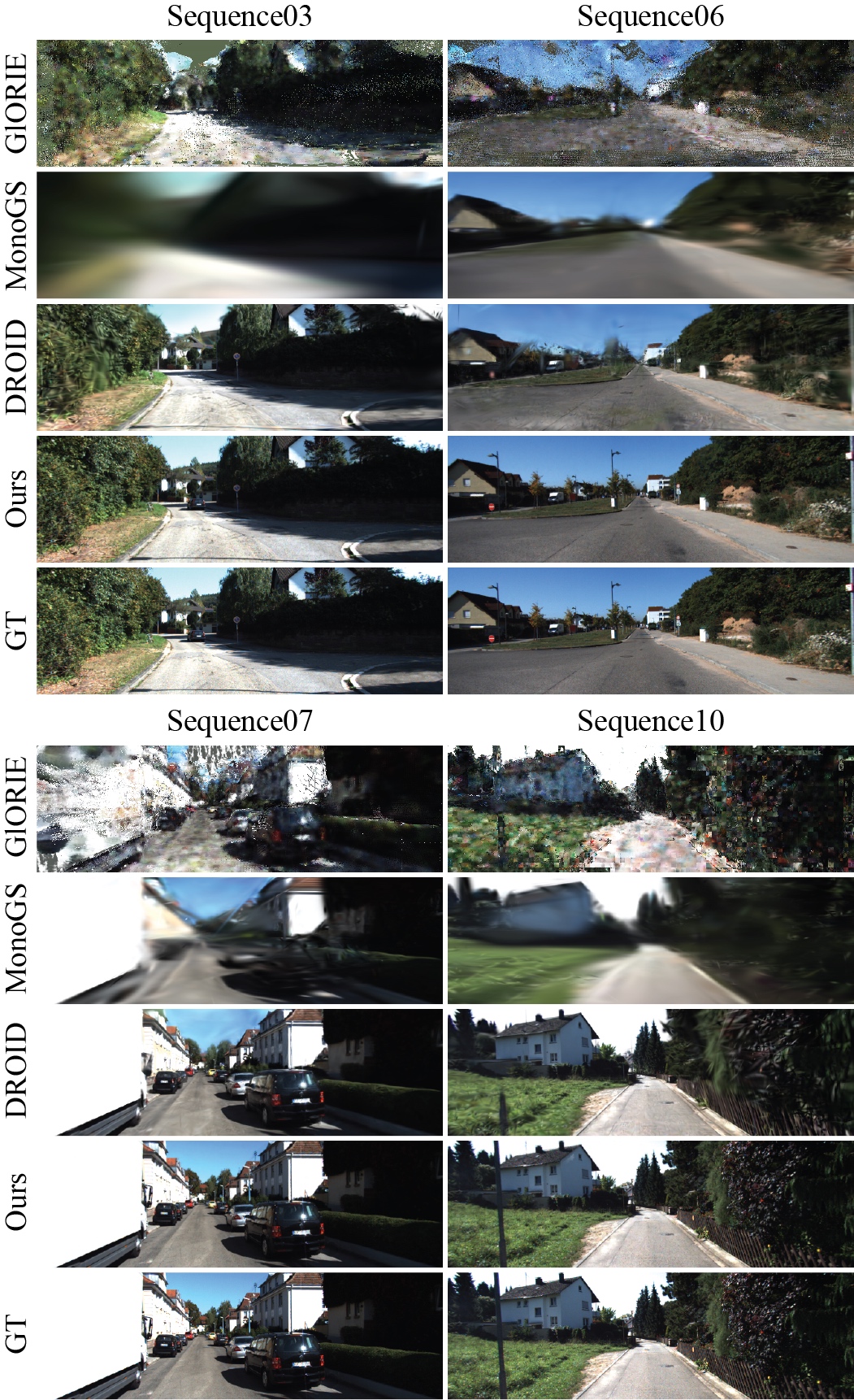}
    \caption{Visual comparisons in rendering on KITTI~\cite{Geiger2012CVPRKITTI}. Please watch our video for more comprehensive results.}
    \label{fig:suppkittirendering}
\end{figure*}

\noindent\textbf{Per-Scene Qualitative Comparisons. }Meanwhile, we provide more visualization results in rendering on Replica~\cite{replica}, TUM-RGBD~\cite{6385773ATERMSE_tumrgbd}, ScanNet~\cite{scannet}, ScanNet++~\cite{yeshwanthliu2023scannetpp}, and KITTI~\cite{Geiger2012CVPRKITTI} in Fig.~\ref{fig:suppreplicarendering} -~\ref{fig:suppkittirendering}. All of these comparisons show that our method can maintain multi-view consistency and acquire better rendering performance than other methods.

\noindent\textbf{Visualization of Deep Flow Prior. }Additionally, we visualize the flow correction predicted by the flow prior to better illustrate its effectiveness during bundle adjustment, as shown in Fig.~\ref{fig:suppdepthflow}. For every pair of views connected by an edge, we optimize the depth and camera poses to minimize the alignment error to the flow prediction from the prior. We visualize the two sets of points to show how the correction from the prior aligns them. As indicated by the error map, the correction will progressively reduce the differences. Finally, the source projection $\overline{a^{kk'}}$ (blue points) aligns closely with the corrected target projection $a^{kk'}$ (red points), as depicted in the point map.

\section{Limitations}
Our method is primarily designed for SLAM in static scenes. When many dynamic objects appear in a scene, the deep flow prior may struggle to provide accurate correspondence corrections, causing tracking to degrade or fail. In addition, each per-pixel planar Gaussian is placed at a single depth along its pixel ray; therefore, sub-pixel structures and pixels mixing foreground and background (e.g., thin wires or object boundaries) cannot be well represented by a single surfel, which may lead to artifacts around depth discontinuities in novel views. Our tracking also relies on the pretrained flow prior, which becomes unreliable under low light, fog, or heavy rain. Although confidence weights in bundle adjustment suppress some outliers, tracking degrades when most pixels are affected. Finally, while we bound the peak GPU memory by keeping only the Gaussians of the current frames on the GPU, the disk storage grows with the length of the sequence.

\section{Code}
Please refer to our project page for code at \url{https://machineperceptionlab.github.io/FlowPlanar-SLAM-Project}.

\section{Video}
We present additional visualizations, including more comprehensive visual comparisons, in the accompanying video. Please watch our video for more details.


\end{document}